\documentclass[a4paper, 12pt]{article}

\usepackage{amsmath, amssymb, amsfonts}  
\usepackage{cases}
\usepackage{fullpage}
\usepackage{geometry}
\usepackage{booktabs}
\usepackage{graphicx}    
\usepackage{url} 
\usepackage{bm}
\usepackage{bbm}
\usepackage{dsfont}
\usepackage{xcolor}
\usepackage{enumerate}
\newcounter{sequation}
\newcounter{stable}
\newcounter{sfigure}
\usepackage[mathscr]{eucal}
\usepackage{subfigure}
\usepackage{caption}
\usepackage{subcaption}
\usepackage{theorem}

\providecommand{\sdbarinitial}[1]{}

{\theorembodyfont{\upshape}

}

\usepackage{amsmath, amssymb, amsfonts}  
\usepackage{cases}

\usepackage{graphicx}    

\usepackage{bm}
\usepackage{bbm}
\usepackage{dsfont}
\usepackage{xcolor}
\usepackage{enumerate}

\usepackage[mathscr]{eucal}
\usepackage{subfigure}
\usepackage{caption}
\usepackage{subcaption}
\usepackage{theorem}
\usepackage{booktabs}
\newcommand{\bo}{\bm{o}}

\newcommand{\bv}{\bm{v}}
\newcommand{\bx}{\bm{x}}

\newcommand{\bz}{\bm{z}}

\newcommand{\bX}{\bm{X}}

\newcommand{\beq}{\begin{equation}}
\newcommand{\eeq}{\end{equation}}
\newcommand{\beqa}{\begin{eqnarray}}
\newcommand{\eeqa}{\end{eqnarray}}
\newcommand{\beqan}{\begin{eqnarray*}}
\newcommand{\eeqan}{\end{eqnarray*}}

\newcommand{\bite}{\begin{itemize}}
\newcommand{\eite}{\end{itemize}}
\newcommand{\benu}{\begin{enumerate}}
\newcommand{\eenu}{\end{enumerate}}

\definecolor{darkpastelgreen}{rgb}{0.01, 0.75, 0.24}

\usepackage[most]{tcolorbox}

\newtcolorbox{sidebar}{
    colback=white,
    colframe=black,
    boxrule=0.8pt,
    arc=0pt,
    left=8pt,
    right=8pt,
    top=8pt,
    bottom=8pt,
    breakable
}

\renewcommand{\thesequation}{S\arabic{sequation}}

\newenvironment{sequation}
{%
    \refstepcounter{sequation}%
    \begin{equation*}
    \tag{\thesequation}
}
{%
    \end{equation*}
}
\begin{document}

\title{Self-Attention Dynamics in Transformers\\
{\large An overview from a dynamical systems perspective}}

\author{Chenglong Li and Claudio Altafini}


\date{}
\maketitle
%

\begin{abstract}

The aim of this paper is to provide a self-contained introduction to transformers which is accessible to scientists with a control or dynamical systems background but no prior knowledge in machine learning.

In particular, an objective is to show how the core structure of a transformer, namely its self-attention mechanism, can be represented as a multiagent dynamical system, in which the state is a vectorial representation of the transformer's tokens, and each state update corresponds to the tokens passing through a layer of the transformer. 
In a layer, all tokens are subject to the same operations, but with so-called attention coefficients that depend on the tokens themselves, hence the name self-attention dynamics given to this mechanism. 
The multiagent structure follows from the fact that tokens interact with each other at each update through these attention coefficients. 
The self-attention dynamics allows to explain some of the phenomena characteristic of real transformers through the lens of multiagent dynamics, like their tendency to convergence to consensus and to align along a predictable direction.

The paper also provides pointers to a few problems that still need to be fully understood analytically. 

\end{abstract}

Invented around a decade ago \cite{vaswani2017attention}, transformer architectures have rapidly become the core foundation algorithm for many problems in Machine Learning (ML), ranging from classification to generation, from coding to reasoning, see \cite{lin2022survey} for a survey and e.g. \cite{Han2020ASO, llmgensurvey,AlphaCode,Huang2022TowardsRI} for applications to vision, language, code generation, and reasoning, respectively. Further surveys cover e.g. multimodal learning \cite{xu2023multimodal} and time series \cite{wen2022transformers}. 
In particular, transformers are the ``brain'' behind today's Large Language Models (LLMs), which are considered by some ``one of the most consequential technologies in human history'' \cite{anthropic2026prospectus} and in just few years have been capable of creating an industry in the scale of the trillion dollars. 

So what is a transformer? It is a deep learning neural network that, unlike its predecessors (such as recurrent neural networks or convolutional neural networks) which process their data in a sequential manner, has the ability to process them in parallel. 
For instance, in the case of LLM the input of a transformer is a textual prompt, which is split into elementary tokens (words or parts of words), all mapped simultaneously through the transformer algorithm itself, yielding at the output a probability distribution for the prediction of next token. The new token (i.e., word) is appended to the existing sequence of words and the process is repeated until a complete text is generated. 

A transformer is composed of a sequence of layers, basic blocks consisting of algebraic operations performed on the tokens (matrix multiplications, softmax evaluation, residual additions, normalizations, passages though activation functions, see below for more details). Typically the layers have identical internal structure, and the  elementary operations they perform are the same for all tokens, but their specific numerical values vary from layer to layer, because the parameters are different, and also from token to token, because they depend on how the tokens ``pay attention'' to each other.

More specifically, each layer of a transformer can be subdivided into two main sub-blocks, called attention sub-block and feedforward neural network (FFN). The attention sub-block is the key part on which we focus in this survey, and the main object it contains, the celebrated attention mechanism, is described in detail below. The FFN part is instead often a standard two-layer fully connected neural network, with an activation function, typically a so-called GELU (Gaussian Error Linear Unit)  or SiLU (Sigmoid Linear Unit), both smooth variants of a Rectifier Linear Unit (ReLU). 

Training a transformer means learning a set of parameters, in correspondence of each of the elementary operations mentioned above. In the attention sub-block of each layer, the main learnable parameters consists of four different matrices (or groups of matrices), called query, key, value and output matrices, while in the FFN part the learnable are two matrices of weights and the associated  bias vectors. 
A transformer is trained on datasets of huge size (billions, trillions, or even quadrillions of tokens, if one follows the often cited rule of thumb of 20 tokens per parameter). See Table~\ref{tab:transformers} for an overview of some publicly available transformers.

A trained transformer is used for inference, that is, the learned model (with its parameters kept fixed) is used to generate predictions, classifications, or sequential text. 
There are two broad classes of inference tasks: classification and semantic search tasks like classifying images or translating a text in another language, and generative tasks like producing a text or an image \emph{ex novo}. In classification or search tasks, an ``encoder-only''  structure is normally used, while for generative tasks like predicting the most probable next token a ``decoder-only'' architecture is used \cite{vaswani2017attention}. 
A major difference between the two classes of transformers is that the first uses a bidirectional attention mechanism (that is, each token can attend to all other tokens, no matter if they precede of follow it) while the latter uses a causal attention mechanism (also called ``autoregressive'': a token can only attend to the preceding tokens). 
This difference translates into different structures of the associated attention matrix: bidirectional attention leads to full attention matrices, while causal attention leads to triangular attention matrices. An example of transformer of the first type is BERT \cite{bert}, while an example of a transformer of the second type is GPT \cite{gpt2}. 

\begin{table*}[!htbp]
\caption{Architectural Parameters of some Transformer Models}
\label{tab:transformers}
\centering
\footnotesize
\setlength{\tabcolsep}{5pt}
\resizebox{\textwidth}{!}{%
\begin{tabular}{@{}lcccccccc@{}}
\toprule
& \multicolumn{4}{c}{Mechanism} & \multicolumn{4}{c}{Size} \\
\cmidrule(lr){2-5}\cmidrule(l){6-9}
Model & Arch. & W.S. & P.E. & Attn. & $d$ & $H$ & $T$ & $P$ \\
\midrule
BERT-base \cite{bert}      & Encoder-only    & No         & Learned    & Bidirectional     & 768 & 12 & 12  & 110M \\
ALBERT-base \cite{lan2019albert}  & Encoder-only     & Yes & Learned    & Bidirectional     & 768 & 12 & 12  & 12M \\
T5-small \cite{t5transformer} & Encoder--Decoder & No & Relative & Bidir.\ + Causal & 512 & 8 & 6+6 & 60M \\
GPT2-medium \cite{gpt2} & Decoder-only & No & Learned & Causal & 1024 & 16 & 24 & 345M \\
GPTNeo-2.7B \cite{gptneo} & Decoder-only & No & Learned & Causal & 2560 & 20 & 32 & 2.7B \\
GPT-oss-120b \cite{openai2025gptoss120bgptoss20bmodel} & Decoder-only (MoE) & No & RoPE \cite{rope} & Causal & 2880 & 64 & 36 & 116.8B \\
Mistral-7B \cite{jiang2023mistral7b}  & Decoder-only & No & RoPE & Causal & 4096 & 32 & 32 & 7.3B \\
LLaMA3-8B \cite{llama3modelcard} & Decoder-only & No & RoPE & Causal & 4096 & 32 & 32 & 8.0B \\
LLaMA-65.2B \cite{touvron2023llamaopenefficientfoundation}  & Decoder-only & No & RoPE & Causal &  8192 & 64 & 80 & 65.2B \\
Gemma2-27B \cite{gemma_2024} & Decoder-only & No & RoPE & Causal & 4608 & 32 & 46 & 27.2B \\
DeepSeek-R1 \cite{DeepSeekAI2025DeepSeekR1IR}  & Decoder-only (MoE) & No & RoPE & Causal & 7168 & 128 & 61 & 671B \\
Qwen2.5-72B \cite{qwen2025qwen25technicalreport}  & Decoder-only & No & RoPE & Causal & 8192 & 64 & 80 & 72B \\
GLM-5 \cite{glm5team2026glm5vibecodingagentic} & Decoder-only (MoE) & No & RoPE & Causal & 6144 & 64 & 78 & 744B \\
N-3-Ultra 550B-A55B \cite{nvidia_nemotron_3_ultra_2026} & Hybrid (Mamba + Attn. + MoE) & No & NoPE & Causal & 8192 & 64 & 108 & 550B \\
Mistral Large 4 \cite{hf2026mistrallarge4} & Decoder-only (MoE) & No & RoPE + NoPE & Causal & 6144 & 64 & 72 & 1050B \\
\bottomrule
\end{tabular}
    }
\begin{minipage}{\textwidth}
\centering\scriptsize
Arch.: architecture; W.S.: weight sharing across layers; P.E.: positional encoding; Attn.: attention type;\\
MoE: mixture of experts; RoPE: rotary position embedding; NoPE: no positional embedding; Mamba: SSM architecture; \\
$d$: hidden dimension; $H$: number of attention heads; $T$: number of layers; $P$: number of parameters. 
\end{minipage}

\end{table*}

Like many other ML algorithms, transformers were proposed out of empirical performances, without any formal analysis of their behavior. 
Even now, although our mathematical understanding of their properties has improved considerably, we are still far from having a complete picture of why transformers work so effectively.
One of the approaches that has given the most insight has been to model a transformer as a dynamical system, treating the layer index as time \cite{dutta2021redesigning,sander2022sinkformers,lu2019understanding,geshkovski2023emergence,geshkovski2025mathematical,wu2024role}.
In this context, sometimes referred to as ``signal propagation'' in the ML literature \cite{noci2022signal}, tokens, represented as real vectors in some ``hidden dimension'' $ d$, are ``transformed'' when passing through a layer in the same way that the state of a  dynamical system does in a discrete-time difference equation. 
Since many tokens are ``transformed'' simultaneously and become coupled during these transformations, the analogy becomes more proper if we consider a multiagent dynamical system\footnote{ Or ``multiparticle'' system, as it is called in some literature, to avoid confusion with AI agents and to connect more quickly to techniques such as mean-field theory \cite{geshkovski2023emergence,geshkovski2025mathematical,alcalde2026quantifying}.}.
This is also the point of view we are considering in this paper: we deal only with inference (i.e., we assume that all parameters are fixed), and represent a transformer as a multiagent dynamical system in which each token is an agent. 


To simplify the analysis, several simplifications are often made in the literature, reviewed in detail in the Box ``Simplifying assumptions for self-attention dynamics''.
One is that the amplitude of the tokens is normalized to 1, which corresponds to say that each token is constrained to live on the unit sphere $ \mathbb{S}^{d-1} $ in $  \mathbb{R}^d $ (normalization is crucial to avoid imploding or exploding gradients during training, but it is useful also at inference time, for a similar reason).
Another simplifying assumption consists in disregarding the effect of the FFN on each layer. 
Yet another simplification consists in assuming that all parameters are identical across layers. Such shared-weight transformers are normally referred to as ``universal'' transformers \cite{dehghani2018universal} and are instrumental in our modeling framework to obtain a time-invariant dynamical system, much simpler to study than the more general time-varying system corresponding to weights that change from layer to layer. 
An example of shared-weight transformer is ALBERT (``A Lite BERT''  \cite{lan2019albert}).

All these simplifying assumptions are meant to focus the analysis on what is the core component of a transformer, namely the attention mechanism. 
In the multiagent system analogy, the attention can be intended as the interaction topology among the agents. It is computed through a row-wise softmax function of an inner product of the token vectors, and it is meant to express how much attention each token is paying to the other tokens, in the form of a probability. 
Since the resulting attention matrix is a function of the tokens themselves, it is often referred to as ``self-attention''. 

So, in essence, the self-attention dynamics is a weighted average multiagent dynamics in which the weights are state dependent. 
This perspective is somewhat related to various models of multiagent systems, and in particular of opinion dynamics.
An example of such multiagent system with state-dependent interconnectivity is the class of so-called bounded confidence models \cite{hegselmann2005opinion,bernardo2024bounded}, as already observed in \cite{geshkovski2025mathematical}. 
In a self-attention model, rather than the distance between states (here tokens), what determines the interaction weights are the convex combinators computed by  the attention mechanism. 
The update rule of the self-attention model is therefore still a weighted average of the states of the other agents/tokens, meaning that each step corresponds to a contraction in token space, like in most multiagent models investigated in the literature \cite{olfati2007consensus}. 
Not surprisingly, asymptotically (i.e., in the ``infinite depth limit'') the self-attention dynamics model leads generically to consensus, that is, all tokens approach the same point on the unit sphere \cite{abella2024asymptotic,altafini2026multistability,geshkovski2025mathematical}. 
Interestingly, this behavior is well-known experimentally under names like ``oversmoothing'', ``token-uniformity'' or ``rank-collapse'', which corresponds to a loss of variability in the output of a transformer, and is a well-documented (and undesirable) phenomenon \cite{dong2021attention,noci2022signal,nguyen2023mitigating,scholkemper2024residual,shi2022revisiting,zhai2023stabilizing,dovonon2024setting}.

While consensus is an asymptotic behavior, a real transformer has only a finite number of layers, hence only a finite number of time steps should be used in a self-attention dynamical system.
The limited time horizon is one of the reasons for which real transformers do not reach consensus in practice.
To further slow down convergence, another trick is to add a so-called residual (or skip) connection, that is, add to the output of the weighted average block (the attention block) the corresponding input of that block. 
In this way a memory of the pre-averaging state is kept and the overall contraction rate decreases \cite{he2016deep}.
Such residual connection renders also the system similar to an Euler discretization of a continuous-time system, and has inspired the use of the corresponding continuous-time ordinary differential equation (ODE) as a surrogate for the self-attention model, simpler to investigate analytically \cite{geshkovski2025mathematical,abella2024asymptotic,altafini2026multistability}.

Apart from consensus, the self-attention dynamics we study can give insight into other properties of a transformer. For instance, in the time-invariant formulation corresponding to shared-weights, also the direction along which the tokens align can be computed from the model \cite{altafini2026multistability,altafini2027asymptotic}. 
This corresponds to the principal eigenvector of a matrix attainable from the value and output weight matrices. The argument behind such an alignment is basically Perron-Frobenius theory applied to the self-attention dynamics. 
A milder form of the result holds also for the time-varying self-attention model (in which the weight matrices change from layer to layer): basically each step of the dynamics can be thought of as a step of the power method (a state vector is projected along the direction of the principal eigenvector of a matrix and then normalized, see \cite{li2026analogies}).
This analogy sheds light into the inner functioning of a transformer, and confirms that the self-attention dynamical model has predictive power on the input-output behavior of a transformer even beyond simple cases.
 
The rest of this paper is organized as follows. We start by giving a detailed description of the structure of a transformer, and then proceed to a thorough analysis of its core, the self-attention dynamics. 
 Possible extensions of the basic mechanism are then discussed and a few illustrative examples are presented. 
 The paper is concluded by listing some open problems of potential interest to a Control Systems audience.

\begin{figure*}[ht]
     \centering            
     \includegraphics[trim=0cm 0cm 0cm 0cm, clip=true,width=0.8\textwidth]{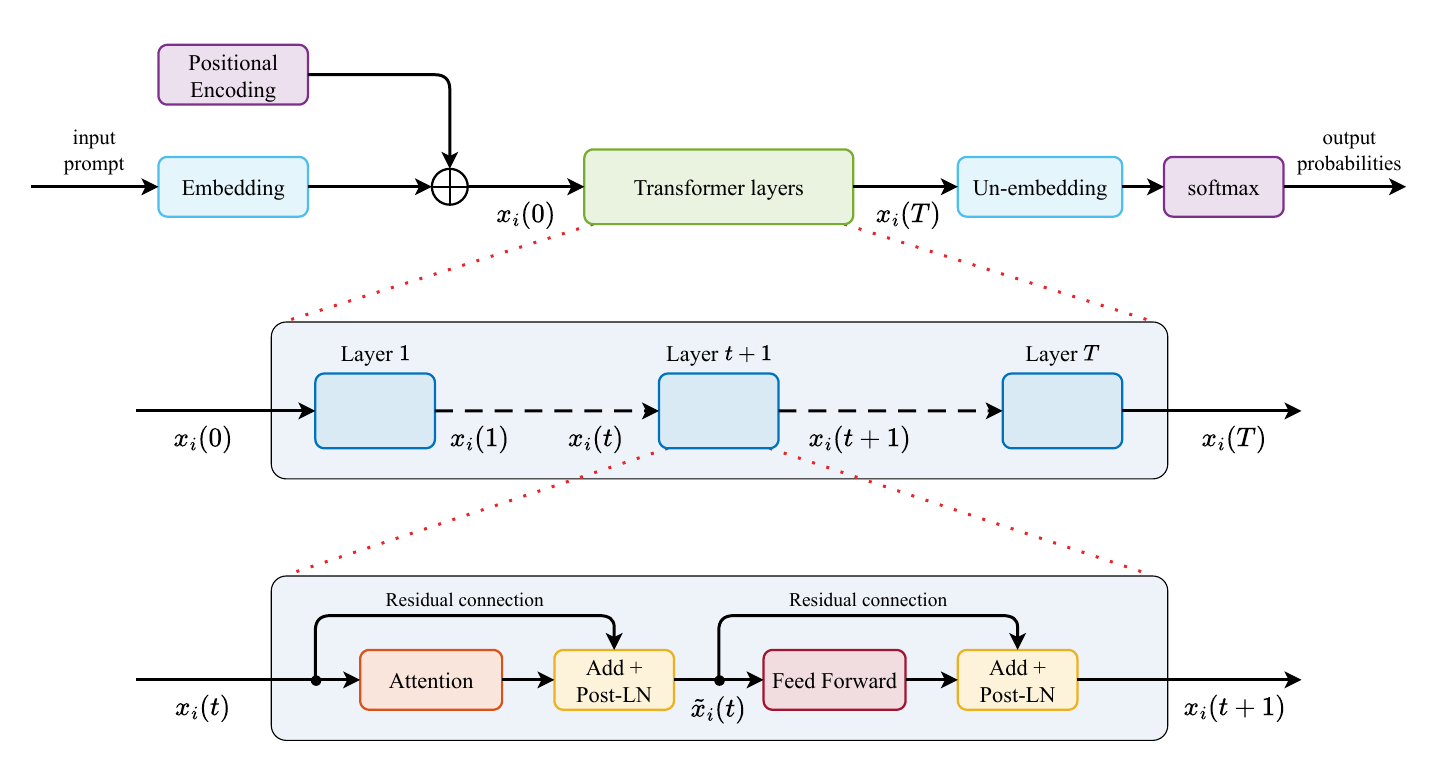}
        \caption{Architecture of a transformer: a standard transformer is composed of an initial part (token embedding and positional encoder), a core of $T$ layers with identical structure, and a terminal part (un-embedding and softmax operations). We focus here on the central part composed of $T$ layers, each of them containing a multi-head self-attention block (MHA), residual connections and  layer normalization (LN) operations, plus a feedforward neural network (FFN). Passing through a layer, the token vectors $ \bx_i $ are updated according to the law: \\
        \begin{minipage}{18cm}
        \begin{center}
$
 \bx_i(t+1)  = {\rm LN}\Big( {\rm LN} \big( \bx_i(t) + {\rm MHA}_i(\bx(t))\big)  + {\rm FFN} \Big( {\rm LN} \big( \bx_i(t) + {\rm MHA}_i(\bx(t))\big) \Big) \Big)
$
\end{center}
\end{minipage}
}
        \label{fig:sketch}
\end{figure*}

\section{Parsing a transformer}

A transformer is composed of an input embedding stage, a series of layers having identical structure, and an output stage which produces probabilities, see scheme in Fig.~\ref{fig:sketch}, top panel.
At first, the input prompts are parsed into ``tokens'', that is, elementary units in which a set of data can be decomposed (words or parts of words for language processing, patches of pixels for image processing, etc.).
 At the embedding stage, each token (e.g., a word or subword) is mapped to a vector in $\mathbb{R}^d$ by a learned embedding matrix $E \in \mathbb{R}^{d \times |\mathcal{V}|}$, where $\mathcal{V}$ denotes the vocabulary. Each token is identified with a one-hot vector in $\mathbb{R}^{|\mathcal{V}|}$, and its embedding is the corresponding column of $E$, so that $E$ acts as a lookup table. Positional information is either added to the embeddings at this stage (absolute positional encodings), injected inside the attention layers (relative encodings such as RoPE), or omitted altogether (NoPE).
If we have $n$ such tokens, then after the embedding we obtain $n$ ``token vectors'', that is, vectorial representations of tokens, $ \bx_i \in \mathbb{R}^d $, $ i=1, \ldots, n$. 
In this paper we use a column vector convention for $ \bx_i $.
This is more natural (or at least more common) when dealing with dynamical systems, but the reader should be aware that most ML literature uses instead a row-vector representation, see Box ``Notation for transformers: column-token vs row-token convention'' for a detailed comparison.
The token vectors $ \bx_i $ pass through a certain number $ T$ of layers having identical internal structure, in which they are ``transformed''. We use the notation $ \bx_i(t) $ to indicate such transformed token vectors where $ t=1, \ldots, T $, denotes the layer index. The tokens pass then through the final part of the transformer, which consists of an un-embedding operation followed by a softmax function which return probabilities (e.g. probability of next token in LLMs).

Here we focus on the central part of the model, given by the transformer layers shown in the middle and lower panels of Fig.~\ref{fig:sketch}.
Inside a layer are two main sub-blocks: one is an attention mechanism and the other a FFN.
The attention mechanism quantifies how much importance a token $ \bx_i $ is giving to the other tokens. 
We describe two versions of it, one (denoted single head) simpler and useful for pedagogical purposed and model analysis, the other (multihead) more complex but closer to a real transformer.
\clearpage
\begin{sidebar}{\textbf{Notation for transformers: column-token vs row-token convention}}
\label{sidebar-struct-bal}

\setcounter{sequation}{0}
\renewcommand{\thesequation}{S\arabic{sequation}}
\setcounter{stable}{0}
\renewcommand{\thestable}{S\arabic{stable}}
\setcounter{sfigure}{0}
\renewcommand{\thesfigure}{S\arabic{sfigure}}

\sdbarinitial{}


%

While in this paper tokens are represented as column vectors $\bx_i \in \mathbb{R}^{d\times 1}$, the standard ML formulation is to represent them as row vectors, and in particular to pack them into a token matrix 
\[
 \bX_t = \begin{bmatrix} \bx_1(t)^T  \\ \vdots \\ \bx_n(t)^T \end{bmatrix} \in \mathbb{R}^{n \times d }.
 \]
 At layer $ t$, the standard learned matrices for the $ h$-th head of a transformer, as found in the ML literature, are denoted $ W_{Q,t}^{(h)} $, $W_{K,t}^{(h)} $, $W_{V,t}^{(h)} $, all of dimension $ d \times d_{\rm head} $, and $W_{O,t} $ of dimension $ d \times d $. 
They are related to the weight matrices used in this paper by a transpose: $ F_{Q,t}^{(h)} = (W_{Q,t}^{(h)})^T$, $ F_{K,t}^{(h)}= (W_{K,t}^{(h)})^T$, $ F_{V,t}^{(h)} = (W_{V,t}^{(h)})^T$, and $ F_{O,t} = W_{O,t}^T$.
The ``projected representations'' of the tokens along these weight matrices are normally denoted $ Q_t^{(h)} = \bX_t W_{Q,t}^{(h)} $, $ K_t^{(h)} = \bX_t W_{K,t}^{(h)} $, $ V_t^{(h)} = \bX_t W_{V,t}^{(h)} $, all of dimension $ n \times d_{\rm head}$.  Each head has the attention matrix
\[
\begin{split}
A_t^{(h)} & =  {\rm softmax} \left( \frac{Q_t^{(h)} ( K_t^{(h)})^T }{\sqrt{d_{\rm head}}}\right) \\
 &= {\rm softmax} \left( \frac{\bX_t W_{Q,t}^{(h)}( W_{K,t}^{(h)})^T \bX_t^T}{\sqrt{d_{\rm head}}}\right) \in \mathbb{R}^{n \times n} 
\end{split}
\]
where the softmax function is applied independently across each row, and the scaling factor $ \sqrt{d_{\rm head}} $ is the canonical one used in real transformers (see Box ``Simplifying assumptions for self-attention dynamics''). 
The output of head $h$ is $ O_t^{(h)} = A_t^{(h)} V_t^{(h)} = A_t^{(h)}  \bX_t W_{V,t}^{(h)}  \in \mathbb{R}^{n \times d_{\rm head}} $. 
The multihead outputs are ``concatenated'' along the ``feature dimension'' (horizontal concatenation) and then ``projected'' along the output matrix
\[
\begin{split}
O_t = & {\rm concat} \left(  O_t^{(1)} , \ldots,  O_t^{(H)} \right) W_{O,t} \\
= &\begin{bmatrix}   O_t^{(1)} & \ldots &  O_t^{(H)} \end{bmatrix} W_{O,t} \in \mathbb{R}^{d\times d}
\end{split}
\]
which is the equivalent of \eqref{eq:MHA-1} in the row-token convention. Finally, adding the residual term and the layer normalization, we get that the equivalent of \eqref{eq:LN-resid} is 
\[
\tilde{\bX}_t = {\rm LN}\left( \bX_t + \eta O_t \right).
\]

\end{sidebar}

\paragraph{Single head attention.} 
We want to express how much attention is token $ \bx_i $ giving to token $ \bx_j $ at the $t$-th layer.
The first step consists in multiplying each token by a matrix of weights, called query matrix$, F_{Q,t} $: $ F_{Q,t} \bx_i $ expresses what information token $ \bx_i $ is seeking. 
All weight matrices we consider in this paper are assumed to be known (learned during the training of the transformer). As they can change from layer to layer, we use a double subscript (as in $ F_{Q,t}$) to indicate the layer index. Oddly enough, matrix-vector multiplications like $ F_{Q,t} \bx_i $ are called ``projections'' in the ML  literature. 
Another weight matrix, denote key, $ F_{K,t} $, is used instead to express what information a token $ \bx_j $ can provide. The combination of ``demand'' and ``offer'' is done through an inner product: $ \langle F_{Q,t} \bx_i, \, F_{K,t} \bx_j \rangle$. To make this inner product into a probability, expressing how much attention $ \bx_i $ is giving to $\bx_j $, one uses a (row-wise) softmax function:
\beq
A_{t,ij}(\bx) = {\rm softmax} \Big( \langle F_{Q,t} \bm{x}_i, F_{K,t} \bm{x}_j \rangle \Big)  = \frac{e^{\langle F_{Q,t} \bx_i, F_{K,t} \bx_j \rangle } }{\sum_{\ell=1}^n e^{\langle F_{Q,t} \bx_i, F_{K,t} \bx_\ell \rangle } } ,
\label{eq:att-single-1}
\eeq
where $ \bx$ is the stack of all tokens $ \bx_1, \ldots, \bx_n $.
By construction it is $ A_{t,ij}(\bx) \geq 0 $. 
The attention matrix $A_t(\bx) \in \mathbb{R}^{n \times n } $, whose entries are the $ A_{t,ij}(\bx) $, is a row-stochastic matrix: $ A_t(\bx) \mathds{1} = \mathds{1}$, that is, $ \sum_{j=1}^n A_{t,ij}(\bx) =1 $ is the total probability along the rows of $A_t(\bx)$. 
The attention matrix $A_t(\bx) $ depends on the values of the tokens themselves: for this reason the mechanism is called ``self-attention''.

The attention coefficients $ A_{t,ij}(\bx)  $ are used to construct a (state-dependent) convex combination of the tokens $ \sum_{j=1}^n A_{t,ij}(\bx) \bx_j $, which, multiplied by a third weight matrix $F_{V,t} $ called value matrix, forms the output of the attention block:
\beq
\bo_i = F_{V,t}  \sum_{j=1}^n A_{t,ij}(\bx) \bx_j .
\label{eq;attent-singlehead-out}
\eeq

\paragraph{Multihead attention.}  In real transformers, the attention mechanism is implemented in a ``multihead'' form: several attention heads operate in parallel, each with its own query, key and value matrices and hence its own attention matrix. Each head modifies a different low-dimensional part of the full token vectors, so that a token can attend differently to other tokens with regard to different features. Let $H \geq 1$ be the number of heads, each of dimension $ d_{\rm head}= d/H$.
Then, at layer $t$,  we have to consider a number $H$ of query, key and value matrices, denoted $ F_{Q,t}^{(h)}$, $ F_{K,t}^{(h)}$, $ F_{V,t}^{(h)}$, $h =1, \ldots, H$, each of dimension $ d_{\rm head} \times d $.
The query and key matrices give rise of $H$ inner products, which exponentiated and divided by the partition function lead to $H$ attention matrices $ A_t^{(h)}(\bx) $ of components
\beq
A_{t,ij}^{(h)}(\bx) = \frac{e^{\langle F_{Q,t}^{(h)} \bx_i, F_{K,t}^{(h)} \bx_j \rangle } }{\sum_{\ell=1}^n e^{\langle F_{Q,t}^{(h)} \bx_i, F_{K,t}^{(h)} \bx_\ell \rangle } } , \quad h = 1, \ldots, H.
\label{eq:att-multihead}
\eeq
This expression is analogous to \eqref{eq:att-single-1} and in fact it still produces a row-stochastic matrix $ A_t^{(h)}(\bx) \in \mathbb{R}^{n\times n}$.
When the convex combination $ \sum_{j=1}^n A_{t,ij}^{(h)}(\bx) \bx_j $ is multiplied by the head's value matrix $ F_{V,t}^{(h)} \in \mathbb{R}^{d_{\rm head} \times d} $, we obtain instead a shorter vector $ \bo_i ^{(h)}= F_{V,t}^{(h)}  \sum_{j=1}^n A_{t,ij}^{(h)}(\bx) \bx_j \in \mathbb{R}^{d_{\rm head}}  $. The $H$ vectors $ \bo_i ^{(h)} $ are then ``concatenated'' into a tall vector: $  \bar{\bo}_i =[ (\bo_1^{(h)})^T \ldots  (\bo_H^{(h)})^T]^T \in \mathbb{R}^d$. 
The multihead mechanism given versatility: it allows to have $H$ sections of the vector $ \bar{\bo}_i $ that ``attend to'' different convex combinations of the tokens. 
To complete the multihead version of the attention mechanism, we need a further weight matrix, called the output matrix $ F_{O,t} \in \mathbb{R}^{d\times d }$.  
The output of the attention block is then $ \bo_i = F_{O,t} \bar{\bo}_i $.
In our column-token convention, if we want a compact notation for the entire multihead attention block it is convenient to introduce $ d \times d $ zero-padded versions of the value matrices $ F_{V,t}^{(h)}$, where nonzero terms appear only in correspondence of the rows ``assigned'' to a head:
\[
\bar{F}_{V,t}^{(1)}  = \begin{bmatrix} F_{V,t}^{(1)} \\ 0 \\ \vdots \\ 0  \end{bmatrix}, \ldots,  \bar{F}_{V,t}^{(H)} = \begin{bmatrix} 0 \\ 0 \\ \vdots \\ F_{V,t}^{(H)}   \end{bmatrix}.
\]
Then, the overall expression for the multihead attention (MHA) block is 
\beq
 \bo_i := {\rm MHA}_i(\bx) = F_{O,t} \sum_{h=1}^H \bar{F}_{V,t}^{(h)}  \sum_{j=1}^n A_{t,ij}^{(h)}(\bx) \bx_j .
\label{eq:MHA-1}
\eeq

\paragraph{Residual connection, layer normalization, and FFN.}
Following the scheme of Fig.~\ref{fig:sketch}, the output of the attention block $ \bo_i$ is then added to its input $ \bx_i $.
This addition operation is called a residual (or skip) connection. A scalar $ \eta >0 $ can be included to express the relative importance of $ \bo_i $ w.r.t. $ \bx_i $ \cite{noci2022signal}. 
The sum of these two terms is then normalized. Denoting $ {\rm LN}(\cdot) $ this normalization operation:
\beq
\tilde{\bx}_i(t) = {\rm LN}\left( \bx_i (t)  + \eta \bo_i(t) \right) .
\label{eq:LN-resid}
\eeq
The aim of the normalization operation $ {\rm LN}(\cdot) $ is to avoid an explosion (or implosion) of the token norm. 
In transformers such as GPT, $ {\rm LN}(\cdot ) $ is a special affine map called $ {\rm LayerNorm}(\cdot) $, see Box ``Simplifying assumptions for self-attention dynamics''. 
In this paper (and indeed in most of the mathematically-oriented papers on transformers \cite{geshkovski2025mathematical}) we consider instead a simplified $ {\rm LN}(\cdot )$ operation, namely an $ L_2 $ normalization
\beq
{\rm LN}(\bz) = \frac{\bz}{\| \bz \|} ,
\label{eq:L2-norm}
\eeq
which has the advantage of being mathematically more treatable: it produces unit length vectors, i.e., the token vectors are confined to live on the unit sphere $ \mathbb{S}^{d-1} \subset \mathbb{R}^d $. 
Different transformers place the $ {\rm LN}(\cdot ) $ operation in different positions inside a layer. 
The version shown in Fig.~\ref{fig:sketch} is normally referred to as ``PostLN''. Other versions include ``PreLN'', and ``PeriLN'', see \cite{karagodin2026normalization} for a detailed survey. 

The normalized vector $ \tilde{\bx}_i(t) $ in \eqref{eq:LN-resid} is then mapped through a FFN, usually composed of a 2-layer perceptron which can be expressed by a formula like the following:
\beq
\hat{\bx}_i(t) := {\rm FFN}(\tilde{\bx}_i(t)) = W_{2,t} \sigma \left( W_{1,t} \tilde{\bx}_i(t) + \bm{b}_{1,t} \right) + \bm{b}_{2,t} 
\label{eq:FFN-1}
\eeq
where $ W_{1,t} \in \mathbb{R}^{d_f \times d } $ and $ W_{2,t} \in \mathbb{R}^{d \times d_f } $ are matrices of weights (with $ d_f > d $) and $ \bm{b}_{1,t}\in \mathbb{R}^{d_f} $, $ \bm{b}_{2,t}\in \mathbb{R}^{d} $ are bias terms. 
The activation function $ \sigma(\cdot) $ is normally a GELU or a SiLU function (a smooth cousin of a ReLU). 
Extra ingredients like residual connection and a further normalization analogous to \eqref{eq:LN-resid} are normally included also in the FFN block.

Combining \eqref{eq:MHA-1}, \eqref{eq:LN-resid} and \eqref{eq:FFN-1}, the complete expression for a transformer layer is 
\beq
\begin{split}
\tilde{\bx}_i (t) & = {\rm LN}\left(\bx_i(t) + {\rm MHA}_i(\bx(t)) \right) \\
\bx_i(t+1) & = {\rm LN}\left( \tilde{\bx}_i (t) 
+ {\rm FFN} (\tilde{\bx}_i(t) )\right) .
\end{split}
\label{eq:full-layer}
\eeq
for  $ t=1, \ldots, T$.
Notice the parallelism of a transformer with respect to its tokens: all tokens $ \bx_i $, $ i=1, \ldots, n$, pass through the same operations, and make use of the same weights.
The only difference from token to token is in the attention weights $ A_{t,ij}^{(h)}(\bx) $: as the softmax operation in \eqref{eq:att-single-1} and \eqref{eq:att-multihead} is applied rowwise, each token update depends on all other tokens, but the explicit coefficient in each row of \eqref{eq:att-single-1} and \eqref{eq:att-multihead} depends on the ``self'' state $ \bx_i(t)$, hence vary from row to row.

\begin{sidebar}{\textbf{Simplifying assumptions for self-attention dynamics}}
\label{sidebar-struct-bal}

\setcounter{sequation}{0}
\renewcommand{\thesequation}{S\arabic{sequation}}
\setcounter{stable}{0}
\renewcommand{\thestable}{S\arabic{stable}}
\setcounter{sfigure}{0}
\renewcommand{\thesfigure}{S\arabic{sfigure}}
\sdbarinitial{}

In this box we provide a detailed overview of the various simplifying assumptions behind the formulation of the self-attention dynamics models \eqref{eq:self-att-simple1} and \eqref{eq:single-ode}. 


%

\benu

\item {\bf No embedding layer and positional encoding} (Assumption A1). 
Each word of the vocabulary is first identified with a one-hot vector, whose dimension is the vocabulary size ($\gg$ hidden dimension $d$). The embedding layer is a learned map from this space to $\mathbb{R}^d$, so that each word is represented by a dense vector in $\mathbb{R}^d$. Since full attention is permutation equivariant \cite{S_Permutation_Equivariance}, the position $i$ of a token must be injected separately by a positional encoder. Absolute encodings add to $x_i$ a learned or sinusoidal vector depending only on $i$, whereas relative encodings such as RoPE rotate $F_{Q,t}x_i$ and $F_{K,t}x_j$ by angles proportional to $i$ and $j$, so that the attention score depends on the position only through $i - j$. The un-embedding layer (which is also disregarded) is a learned map from $\mathbb{R}^d $ back to the space of dimension equal to the vocabulary size, so that each final token vector $x_i(T)$ is mapped into a vector of scores, one for each word of the vocabulary. A softmax function then converts these scores into probabilities.

\item {\bf No feedforward neural network (FFN)} (A2). The FFN \eqref{eq:FFN-1} is applied to each token separately, with the same weights for all tokens. 
Unlike the attention block, which couples the tokens and hence is crucial to capture their interacting behavior, the FFN is a nonlinear static map acting on the state of each token individually, and hence does not contribute to the multiagent perspective.
This why it is disregarded here, as in most mathematically-oriented papers \cite{geshkovski2025mathematical,abella2024asymptotic,geshkovski2023emergence}. When the FFN is included, consensus among the tokens is preserved \cite{geshkovski2023emergence}, but the direction of alignment is modified, because the FFN ``deforms'' the token space at each layer \cite{li2026analogies}.

\item {\bf Continuous-time vs discrete-time.}
 A real transformer is best captured by a discrete-time model like \eqref{eq:full-layer}, or its simplification \eqref{eq:self-att-simple1}. 
The continuous-time model \eqref{eq:single-ode} corresponds to a continuum of layers which is of course an idealization. Its widespread use is due to the simpler analysis it requires, and also by the fact that it leads more directly to formulations based on mean-field methods, quite popular in this context  \cite{S_bruno2025emergence,S_burger2025analysis,geshkovski2024dynamic}.

\item {\bf Finite vs infinite time horizon} (in both continuous-time and discrete-time). 
Whether in continuous-time or in discrete-time, an asymptotic analysis requires the time horizon to go to $ \infty$.
Real transformers have instead a finite number of layers (up to a hundred, for modern commercial transformers), see Table~\ref{tab:transformers}. In a model like \eqref{eq:full-layer}, the convergence speed in this finite-time horizon can be modulated by the parameter $ \eta $ (see \eqref{eq:LN-resid}), which weight the relative importance of the residual part (which skips the attention block) w.r.t. the output of the attention block. 
The higher is $ \eta $ the more importance is given to the averaging effect of the attention block, hence the more consensus-like behavior is induced in the transformer
 \cite{noci2022signal}.

\item {\bf Shared vs layer-dependent weights} (A3). Normally, in a transformer the weight matrices vary from layer to layer. This concerns the matrices $ F_{Q,t}^{(h)}$, $ F_{K,t}^{(h)}$, $ F_{V,t}^{(h)}$, and $ F_{O,t} $, and also the matrices/biases in the FFN part. 
There is however a special class of transformer, called shared-weight or ``universal'' \cite{dehghani2018universal}, in which all matrices are identical across all layers.
Layer-depending weights lead to a time-varying self-attention dynamics, while shared-weights lead to the time-invariant setting studied in detail in this paper.

 \item {\bf No scaling factor in attention matrix.} A scaling factor in the attention matrix, most times simply a division by $ \sqrt{d_{\rm head}}$, but sometimes a more general tunable inverse temperature factor $ \beta $, is disregarded. 
 Such inverse temperature factor modifies the attention matrix as
 \begin{sequation}
 A_{t,ij}(\bx)   = \frac{e^{\beta \langle F_{Q,t} \bx_i, F_{K,t} \bx_j \rangle } }{\sum_{\ell=1}^n e^{\beta \langle F_{Q,t} \bx_i, F_{K,t} \bx_\ell \rangle } } .
 \label{eq:att-beta}
 \end{sequation}
 Its effect differs in the regimes $ \beta<1 $ and $ \beta>1 $.
 The  regime $ \beta<1 $ favors uniformity in the attention coefficients.
 For instance when $ \beta\to 0$, it is $ A_{ij}(\bx) \to \frac{1}{n}$, and we recover the multiagent Oja flow \eqref{eq:self-att-simple2}. 
 The regime $ \beta >1 $ is instead particularly invasive in the self-attention dynamics as it leads to states that are metastable, that is, complex intermediate states that are not equilibria, but that require a long time horizon to change \cite{geshkovski2025mathematical}. 
A bias term in the attention matrix is also disregarded.

\item {\bf Full vs masked attention matrix} (A4). The full attention matrix considered here ($ A_{ij}(\bx) \neq 0 $ for all $ i,\, j$) means that each token is influenced by all other tokens. This model may not be adequate e.g. when generating text: the current word should depend on the past words, but not on the future words.
Causal attention corresponds to an attention matrix which is lower triangular:
\[
A_{ij}=\begin{cases}
  \frac{e^{ \langle F_{Q,t} \bx_i, F_{K,t} \bx_j \rangle } }{\sum_{\ell \leq i} e^{ \langle F_{Q,t} \bx_i, F_{K,t} \bx_\ell \rangle } } & \text{if } i\geq  j \\ 
 0 & \text{if } i <j 
 \end{cases}
 \]
and it is still a row-stochastic matrix. 
Other masking patterns restrict each token to a local window around its position, either in both directions (bidirectional sliding window \cite{S_Beltagy2020LongformerTL}) or only towards the past (unidirectional sliding window, i.e., a causal mask with a finite window \cite{jiang2023mistral7b}).

\item {\bf Single-head attention  vs multihead attention} (A5). Real transformers are normally multihead, because the multiple heads allows to capture different aspects of attention with the same number of tokens and the same dimension $ d$. 
The difference is explained in the main text, in particular in the section ``Parsing a transformer''.

 \item {\bf Value matrix $F_V$ is symmetric vs general}, but still with a real, positive, strictly dominant eigenvalue (A7). 
 Not much changes in the behavior of the self-attention model, see section ``Extensions and Generalizations''.

\item {\bf $ L_2 $ normalization instead of (affine) $ {\rm LayerNorm}(\cdot )$} (A6)
In transformers, the most common normalization operation is a so-called $ {\rm LayerNorm}(\cdot)$, obtained by subtracting the mean of the token components, dividing by the standard deviation, rescaling each component of the token by different real numbers (using an Hadamard elementwise vector product), and adding a bias term 
\[
{\rm LN}(\bz) = {\rm LayerNorm}(\bz) = \bm{\gamma} \circ \frac{\bz - {\rm mean}(\bz) }{{\rm std}(\bz) } + \bm{\beta} 
\] 
where $ \bm{\gamma} $ and $\bm{\beta}$ are learned vectors of weights in $ \mathbb{R}^d $. 
Its effect is to  prevent exploding or vanishing gradients and to stabilize training. 
An alternative, used for instance in LLaMA, is a root mean square (RMS) normalization, a faster, memory-efficient variant that scales inputs using the RMS without performing the mean-shifting step. Similar to a RMS, but more analytically tractable, is an $L_2 $ normalization like \eqref{eq:L2-norm}, which renders its input unitary.

\eenu


\end{sidebar}

\section{Self-attention dynamics}
Eq.~\eqref{eq:full-layer} looks suspiciously like a discrete-time dynamical  system, provided we treat the layer index $ t=1, \ldots, T$ as time axis. 
This is the approach normally followed in the literature when one wants to do a mathematical analysis of a transformer \cite{dutta2021redesigning,sander2022sinkformers,lu2019understanding,geshkovski2023emergence,geshkovski2025mathematical,wu2024role}. 
The token vectors $ \bx_i(t)$, $ i=1, \ldots, n$, are treated as a collection of state vectors which get modified by \eqref{eq:full-layer} as the layer index (i.e., time) $t$ grows. 
From \eqref{eq;attent-singlehead-out} (or \eqref{eq:MHA-1}), the $n$ token vectors $ \bx_i $ are coupled by the attention coefficients, hence we can refer to \eqref{eq:full-layer} as a ``multiagent dynamics'' (as already mentioned, in the ML literature, \eqref{eq:full-layer} is often referred to as a ``multiparticle dynamics'').

As a dynamical system, the complete model~\eqref{eq:full-layer} is highly complex to investigate.
To get some insight, it is convenient to focus of a simplified version of it.
In particular, we make the following simplifying assumptions, commented more in detail in the Box ``Simplifying assumptions for self-attention dynamics'':
\begin{itemize}
\item[A1:] No embedding layer or positional encoder. Similarly, no un-embedding map or terminal softmax.
\item[A2:] No FFN block. 
\item[A3:] Shared-weights: all weight matrices are identical in all layers, meaning that we can drop the subindex $t$ in all $ F_{\ast,t}$ weight matrices.
\item[A4:] Full attention: all $ A_{t,ij}(\bx) \neq 0 $ (all tokens attend to all other tokens, disregarding e.g. causality considerations).
\item[A5:] Single head: we use \eqref{eq;attent-singlehead-out} instead of  \eqref{eq:MHA-1}.
\item[A6:] $ L_2 $ normalization \eqref{eq:L2-norm} instead of $ {\rm LayerNorm}(\cdot) $: the tokens have unit norm, $ \bx_i(t) \in \mathbb{S}^{d-1}$ for all $ t=1, \ldots, T $ and $ i=1, \ldots, n$. 
\end{itemize}

Under these assumptions, the model~\eqref{eq:full-layer} becomes the following: 
\beq
\bm{x}_i(t+1) = \frac{ \bm{x}_i(t) + \eta F_V \sum_{j=1}^n A_{ij} (\bm{x}(t))  \bm{x}_j(t) }{\| \bm{x}_i(t) + \eta F_V \sum_{j=1}^n A_{ij} (\bm{x}(t)) \bm{x}_j(t) \|} , \quad i=1, \ldots, n.
\label{eq:self-att-simple1}
\eeq
Eq.~\eqref{eq:self-att-simple1} is a discrete-time time-invariant multiagent dynamical system, in which the time $t$ is the layer index, the agents are the $ n$ tokens $ \bx_i \in \mathbb{S}^{d-1}$ and the attention matrix plays the role of state-dependent interaction matrix.

The dynamical system paradigm provided by \eqref{eq:self-att-simple1} has been amply exploited in the recent literature \cite{geshkovski2025mathematical}.
Actually, more than \eqref{eq:self-att-simple1}, what has been investigated in the literature is a continuous-time version of \eqref{eq:self-att-simple1}.
In fact, disregarding the denominator (which performs the $ L_2 $ normalization), eq.~\eqref{eq:self-att-simple1} is exactly an Euler step of a multiagent dynamical system, which gives rise to a continuous-time ODE in the limit $ \eta \to 0$. 
In~\eqref{eq:self-att-simple1}, the denominator serves to maintain $ \| \bx_i(t) \|=1 $ for all $t$. 
This extra condition can be imposed on a continuous-time dynamics by means of a projection operator. 
For unit vectors, if $ \bx_i \bx_i^T $ is the projection along $ \bx_i $ (and in fact $ \bx_i \bx_i^T \bx_i = \bx_i $), then $ I - \bx_i \bx_i^T $ is the projection along the orthogonal complement of $ \bx_i$, and it can be used to obtain a length-preserving ODE for $ \bx_i $: 
\beq
\dot{\bx}_i = (I - \bx_i \bx_i^T) F_{V,t} \sum_{j=1}^n A_{t,ij} (\bm{x})  \bm{x}_j, \quad i=1, \ldots, n.
\label{eq:single-ode}
\eeq
In fact, $ \langle \bx_i , \dot{\bx}_i \rangle =0 $, meaning that for the solution of \eqref{eq:single-ode} $ \bx_i(t) \in \mathbb{S}^{d-1}$ for all $t$.

The difference equation \eqref{eq:self-att-simple1} and its continuous-time counterpart \eqref{eq:single-ode} form the simplest possible model of a self-attention dynamics. They are multiagent dynamical systems in which the state of each agent is constrained to live on a sphere. These systems have long been studied in the Systems and Control literature \cite{caponigro2015nonlinear,markdahl2017almost,thunberg2018lifting,zhang2022opinion,zhang2025mixed}.

\paragraph{Equilibria.}
Let us concentrate on the discrete-time system \eqref{eq:self-att-simple1} (the behavior is similar for the continuous-time version \eqref{eq:single-ode}).
What is shown in \cite{altafini2027asymptotic} is that for the model \eqref{eq:self-att-simple1} the eigenvalues and eigenvectors of the value matrix $F_V $ play a prominent role. 
This is particularly evident when $ F_V $ is symmetric, and with a simple, positive, strictly dominant eigenvalue (we call this the principal eigenvalue of $F_V$).
Let $ \lambda_1, \ldots, \lambda_d $ be the eigenvalues of $F_V $ and $ \bv_1, \ldots, \bv_d $ the corresponding eigenvectors, normalized to unit length $ \| \bv_k \| =1$, $ k=1, \ldots, d$. To the previous list of assumption let us add the following.
\bite
\item[A7:] $F_V $ is symmetric, with $ \lambda_1 > \lambda_2 \geq \ldots \geq \lambda_d $, and $ \lambda_1 >0$. 
\eite
Under this extra assumption, arguments in the style of Perron-Frobenius theorem can be invoked also for \eqref{eq:self-att-simple1}.
Consider first the uniform attention case $ A_{ij}(\bx) = \frac{1}{n}$. 
In this special case, the convex combination of tokens becomes an averaging, and the model \eqref{eq:self-att-simple1} becomes 
\beq
\bm{x}_i(t+1) = \frac{ \bm{x}_i(t) + \frac{\eta}{n} F_V \sum_{j=1}^n  \bm{x}_j(t) }{\| \bm{x}_i(t) + \frac{\eta}{n} F_V \sum_{j=1}^n  \bm{x}_j(t) \|} , \quad i=1, \ldots, n
\label{eq:self-att-simple2}
\eeq
which can be considered a step of a ``multiagent power method'' algorithm on the unit sphere: at each $ t$, all the unit-norm vectors $ \bx_i(t)$ get tilted towards the direction of the principal eigenvector $ \bv_1 $.
We call the system \eqref{eq:self-att-simple2} a ``multiagent Oja flow'', for analogy with its continuous-time counterpart studied in \cite{altafini2026multistability}: it mimiks (here in discrete-time and for multiple agents) the behavior of the so-called Oja flow \cite{oja1985stochastic} whose main feature is to discover the principal eigenvector of a matrix, i.e., $ \bv_1 $ \cite{yoshizawa2001convergence}. 
The multiagent Oja flow \eqref{eq:self-att-simple2} is revealing for \eqref{eq:self-att-simple1}, because it lets us compute in a simple way the main classes of equilibria of \eqref{eq:self-att-simple1}.
Before we embark in this calculation, recall first that $ \bx_i $ lives on the sphere $ \mathbb{S}^{d-1}$, while the $ \bv_k \in \mathbb{R}^d$, $ k=1,\ldots, d$, are all unit norm eigenvectors. 
The intersection of the eigenspace $ {\rm span}(\bv_k) $ with $ \mathbb{S}^{d-1}$ is given by the two antipodal points $ \pm \bv_k $.

Recall that a consensus point for the multiagent system \eqref{eq:self-att-simple1} (or \eqref{eq:self-att-simple2}) corresponds to an all-equal state $ \bx_i = \bx_j$ for all $ i, j = 1, \ldots, n$. 
It is not difficult to show that consensus points aligned with the eigenvectors $ \bv_k $ of $F_V $ (or ``antialigned'', i.e., aligned with $ - \bv_k$) are all equilibria of \eqref{eq:self-att-simple2}: $ \bx_i = \bx_j = \bv_k $ implies 
\[
\bv_k = \frac{ \bv_k + \frac{\eta}{n} \bv_k }{ \| \bv_k + \frac{\eta}{n} \bv_k \| } = \frac{\frac{n + \eta}{n}}{\frac{n + \eta}{n}} \frac{\bv_k}{\| \bv_k \|} = \bv_k .
\]
The same holds for ``bipartite consensus'' points, in which some $ \bx_i $ are aligned with $ \bv_k $ and some others with $ - \bv_k $ (the ``bipartite consensus'' terminology is from \cite{altafini2013consensus}). 
For the self-attention dynamics \eqref{eq:self-att-simple1}, in correspondence of one such consensus point, it follows from \eqref{eq:att-single-1} that the attention matrix has entries $ A_{ij}(\bv_k) = \frac{1}{n}$, hence indeed the self-attention dynamics \eqref{eq:self-att-simple1} collapses into the multiagent Oja flow \eqref{eq:self-att-simple2}, meaning that a consensus point aligned with $ \bv_k$, $ k=1, \ldots, d $ (or with $ - \bv_k $) is an equilibrium point also for \eqref{eq:self-att-simple1}. 
A similar argument holds also for bipartite consensus equilibria. 
Two more classes of equilibria are present in \eqref{eq:self-att-simple1}: ``polygonal'' equilibria (so called because in simpler settings they form spherical polygons, see \cite{caponigro2015nonlinear}), and ``clustering'' equilibria, in which the tokens form groups of identical vectors, but not aligned with $ \pm \bv_k $ and neither in antipodal positions with each other.
Summarizing, the complete locus of equilibria of \eqref{eq:self-att-simple1} is as follows:
\benu
\item Consensus equilibria aligned with $ \bv_k $ (or $ - \bv_k$), $ k=1, \ldots, d$.
\item Bipartite consensus equilibria aligned with $ \pm \bv_k $, $ k=1, \ldots, d$.
\item Polygonal equilibria where $ F_V \sum_{j=1}^n A_{ij} (\bm{x})  \bm{x}_j =0$.
\item Clustering equilibria: $m$ groups of identical vectors, where $m$ is the (generic) rank of the attention matrix at that equilibrium.
\eenu
See \cite{altafini2027asymptotic} for a detailed calculation.
Numerically, we observe that the first two classes are most common and more crucial to the long-term behavior of the system \eqref{eq:self-att-simple1}.
The continuous-time equivalent model \eqref{eq:single-ode} has a similar classification, see \cite{altafini2026multistability}.

\paragraph{Stability.}
The trajectories of \eqref{eq:self-att-simple1} (and those of \eqref{eq:single-ode}) are bounded to the product of spheres $ ( \mathbb{S}^{d-1} )^n$, and never diverge. Numerically we observe that, under an assumption like A7, they always converge to an equilibrium point. 
When it comes to a formal analysis of stability, also in this case the multiagent Oja flow \eqref{eq:self-att-simple2} come to our help, because for this simpler system it can be shown explicitly that all tokens converge asymptotically to the consensus at the principal eigenvector $ \bv_1 $ of $ F_V$ (or at its antipodal point $ - \bv_1 $). 
A Lyapunov function can be used to guarantee that for \eqref{eq:self-att-simple2}  convergence occurs for almost all initial conditions $ \bx_i(0)$. 
The same almost global convergence does not always hold for the self-attention dynamics \eqref{eq:self-att-simple1}. 
It can in fact be shown analytically that both \eqref{eq:self-att-simple1} and \eqref{eq:single-ode} can have multiple locally asymptotically stable equilibria. 
The consensus equilibrium at $ \bv_1 $ remains always the ``main'' attractor, but also some of the bipartite consensus equilibria can be locally asymptotically stable, even though numerically we see very small basins of attractions. 
Such stability properties are shown in \cite{altafini2027asymptotic} through Lyapunov indirect method: the Jacobian of \eqref{eq:self-att-simple1} can be computed explicitly, and so do its eigenvalue/eigenvector structure at both consensus and bipartite consensus equilibria, even though at the cost of excruciating computations. 
Polygonal equilibria are always unstable, while clustering equilibria, for which an analytical characterization is still missing, numerically appear to be sometimes locally stable. 

In summary, the ``core'' dynamical behavior that emerges for the single-head self attention dynamics model  in both discrete-time \eqref{eq:self-att-simple1} and continuous-time  \eqref{eq:single-ode} is that the averaging effect given by the convex combination with the attention coefficients is the dominating effect. Asymptotically this effect normally leads to consensus or sometimes to bipartite consensus (which is another form of consensus).

\section{Extensions and generalizations}

Each of the assumptions that we have made along the way (see Box ``Simplifying assumptions for self-attention dynamics''  for a summary) simplifies the dynamical behavior of a transformer, and also its analysis. 
Relaxing any of them makes the formal analysis of the model more arduous.
We now discuss some of these possible extensions, using a mix of theoretical considerations and numerical observations. 

\paragraph{Multihead instead of a single head.}
If we replace the single head attention with a multihead, while maintaining intact all other assumptions (shared parameters, $ L_2 $ norm, full attention, no embedding, no FFN), then in place of \eqref{eq:self-att-simple2} we get
\beq
\label{eq:update-multihead-auton-bis}
\begin{split}
\bx_i(t+1)  = \frac{\bx_i (t) +\eta F_{O} \sum_{h=1}^H F_{V}^{(h)}  \sum_j A_{ij}^{(h)}(\bx(t)) \bx_j (t)  }{\| \bx_i (t) +\eta F_{O} \sum_{h=1}^H F_{V}^{(h)}  \sum_j A_{ij}^{(h)}(\bx(t)) \bx_j  (t) \|}.
\end{split}
\end{equation}
This model can be investigated using tools similar to those mentioned above for \eqref{eq:self-att-simple1}. In particular, the same classification of equilibria still holds \cite{altafini2027asymptotic}. 
If one observes that at a consensus equilibrium the attention coefficients $ A_{ij}^{(h)} (\bx) $ are still equal to $ \frac{1}{n}$ and can therefore be taken out of the summation, an analogous of the multiagent Oja flow \eqref{eq:self-att-simple2} can be built, with the difference that in place of $F_V $ we have now to use a matrix that lumps together the contribution of the $H$ heads.
This is given by the following ``layer matrix''
\[
F = F_O  \sum_{h=1}^H \bar{F}_V^{(h)} .
\] 
The principal eigenvector of $F$ (which is real if $F$ is symmetric, and which we still have to assume to be associated to a positive, strictly dominant eigenvalue) plays the same role played by the principal eigenvector of $F_V $ in the single head case: consensus aligned along this eigenvector is asymptotically stable, while all other consensus points (aligned with the remaining eigenvectors of $F$) are unstable \cite{altafini2027asymptotic}. 
Less clear is what happens to bipartite consensus equilibria. At the moment we have neither analytical nor numerical evidence showing that these equilibria can be stable. 

\paragraph{Time-varying instead of time-invariant.}
When the weights are not shared across layers, then (in the single head, $ L_2 $ norm, full attention, no embedding, no FFN case) the time-invariant system \eqref{eq:self-att-simple1} is replaced by the time-varying system
\beq
\bm{x}_i(t+1) = \frac{ \bm{x}_i(t) + \eta F_{V,t} \sum_{j=1}^n A_{t,ij} (\bm{x}(t))  \bm{x}_j(t) }{\| \bm{x}_i(t) + \eta F_{V,t} \sum_{j=1}^n A_{t,ij} (\bm{x}(t)) \bm{x}_j(t) \|} , \;\; i=1, \ldots, n.
\label{eq:self-att-simple3}
\eeq
Even if $ F_{V,t} $ is symmetric and with a positive strictly dominant eigenvalue at each $t$, the associated principal eigenvector $ \bv_{1,t} $ is time-varying, hence there is no more fixed direction along which all tokens are steered. 
Nevertheless consensus, intended as the token vectors that align with each other, is still achieved, even though the overall direction of alignment changes with $t$, as shown under certain assumptions on the weight matrices in \cite{abella2024asymptotic}.
Following \cite{li2026analogies}, what can be said is that whenever a principal eigenvector $ \bv_{1,t}$ exists for some $t$, then the corresponding step of \eqref{eq:self-att-simple3} can still be intended as one step of a power method. 
In fact, $ \lambda_{1,t} > \lambda_{k,t}$, $k =2, \ldots, d $, combined with the normalization condition in \eqref{eq:self-att-simple3}, implies that the alignment of $ \bx_i $ with $ \bv_{1,t} $ increases as the tokens pass through the layer. More formally (and considering also the ``antialignment'' with $ - \bv_{1,t}$) we expect that 
\[
| {\rm corr}(\bx_i(t+1), \bv_{1,t}) | > | {\rm corr}(\bx_i(t), \bv_{1,t}) | .
\]
This condition is verified numerically in \cite{li2026analogies} for real transformer weights.

\paragraph{General $ F_V $ instead of symmetrix $ F_V$.}
Recall that in \eqref{eq:self-att-simple1} the eigendirections $ \bv_1, \ldots, \bv_d $ of a symmetric $F_V $  provide the consensus equilibria of the system, with $ \bv_1 $ locally asymptotically stable acting as the main attractor of the weighted average dynamics. 
When $ F_V $ is not symmetric, the eigenvalues can be complex, meaning that oscillatory behavior can appear, and that two-dimensional eigenspaces associated to complex conjugate pairs have to be considered instead of the one-dimensional eigendirections. 
If $F_V $ has a dominant complex conjugate pair of eigenvalues, then a system like \eqref{eq:single-ode} can converge to a limit cycle. 
However, when a principal eigenvalue condition like $ \lambda_1 > {\rm Re}(\lambda_k) $, $ k=2, \ldots, d $ and $ \lambda_1>0$ holds, then not much changes in practice in the asymptotic behavior of \eqref{eq:self-att-simple1} (or \eqref{eq:single-ode}) with respect to the $F_V $ symmetric case: the self-attention dynamics is still dominated by consensus towards the associated principal eigenvector $ \bv_1 $. 
This is specially true when the spectral gap $ \lambda_1 - {\rm Re}(\lambda_2) $ is sufficiently large. 
When instead $ \lambda_1 <0 $, more complex dynamical behaviors can appear, like for instance period-2 oscillations \cite{gao2026nonequilibrium}. 
The same heuristic argument holds also in the multihead case, provided we replace the value matrix $F_V $ with the more general layer matrix $ F$.

\paragraph{Other extensions.}
Many other extensions are possible. Some of them, like using positional encoders, or choosing masked attention instead of a full attention, will likely be investigated in detail in a companion paper of this special issue by the authors of \cite{wu2024role}.

\section{Examples}

\begin{figure*}[!htbp]
     \centering   
      \subfigure[]{
      \begin{minipage}{7cm}
      \centering 
        \includegraphics[trim=1cm 0cm 1cm 1cm, clip=true,width=1\textwidth]{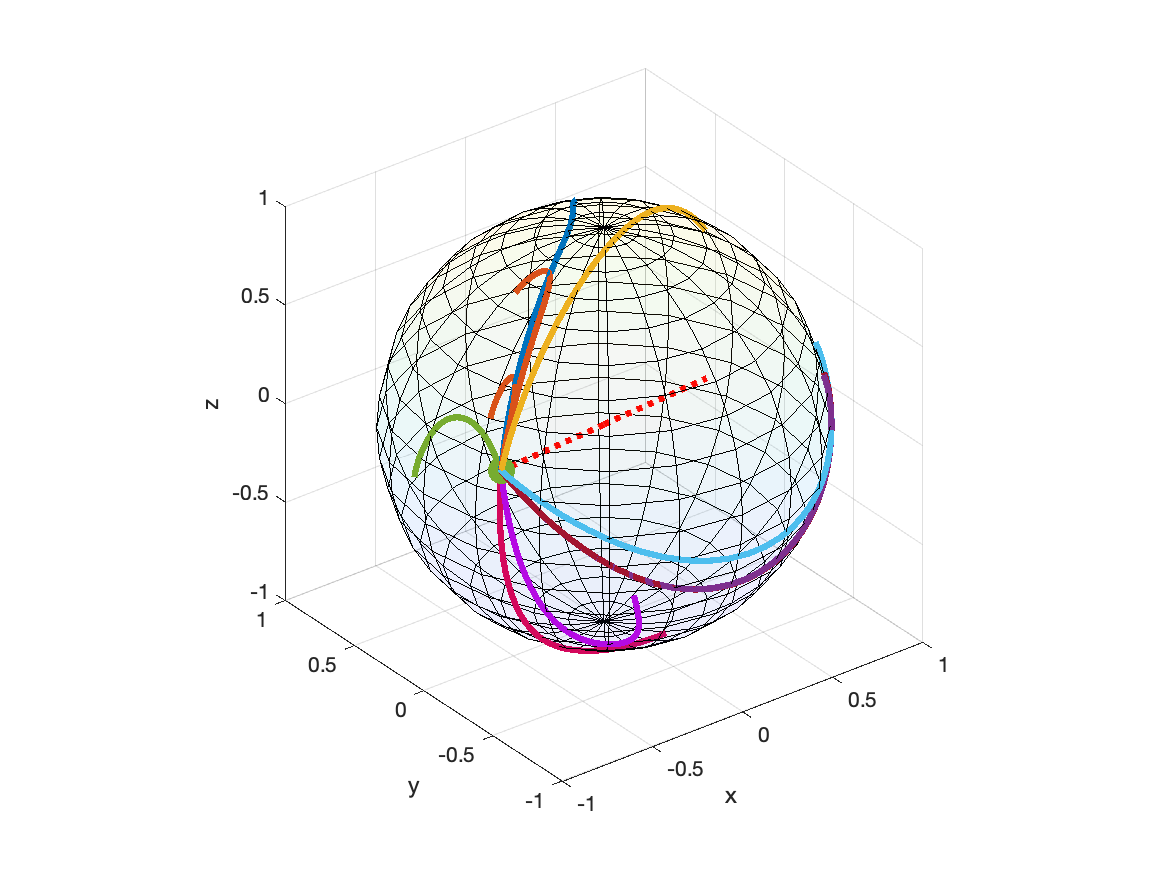}
        \includegraphics[trim=0cm -0.5cm 0cm 0cm, clip=true,width=0.85\textwidth]{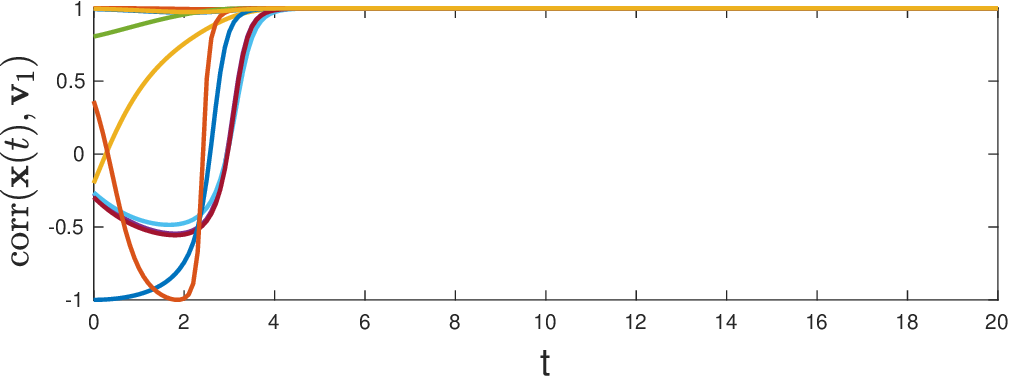}
        \end{minipage}
        }   
      \subfigure[]{
      \begin{minipage}{7cm}
      \centering 
        \includegraphics[trim=1cm 0cm 1cm 1cm, clip=true,width=1\textwidth]{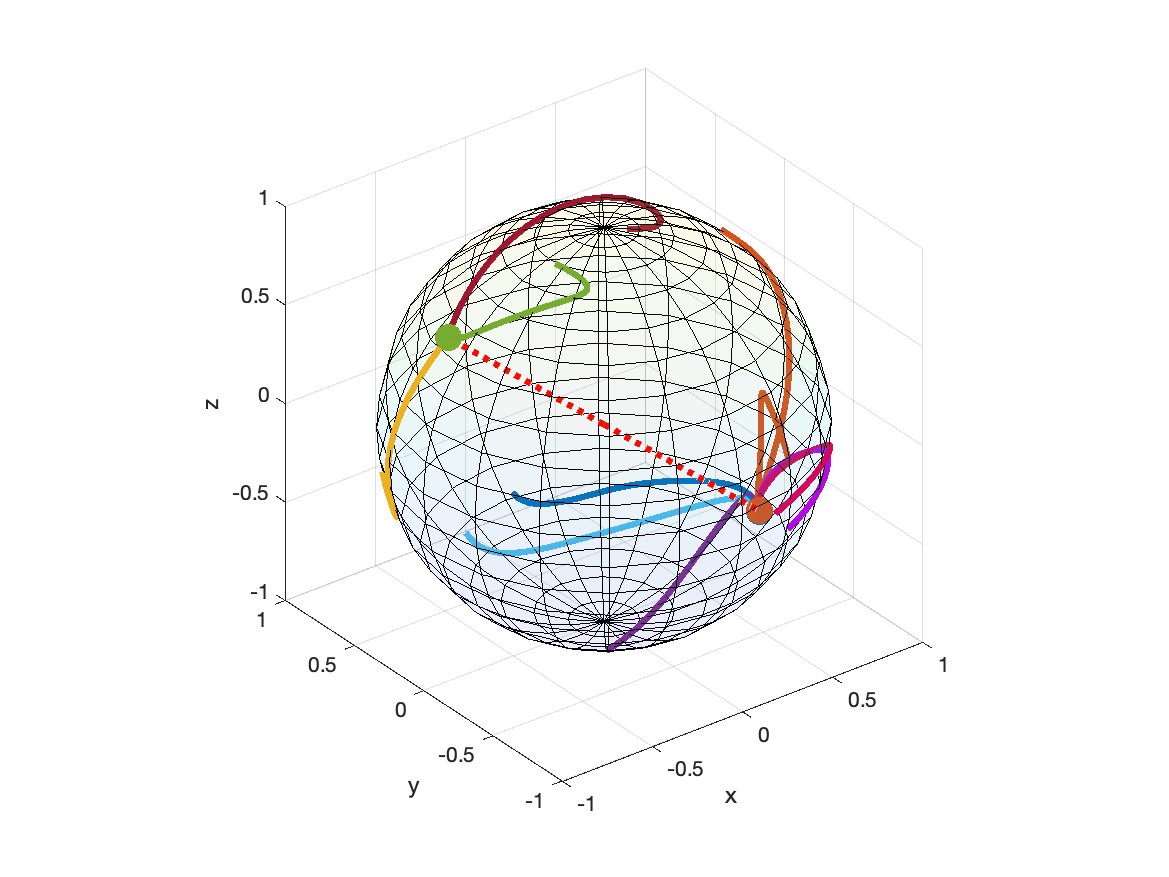}
        \includegraphics[trim=0cm -0.5cm 0cm 0cm, clip=true,width=0.85\textwidth]{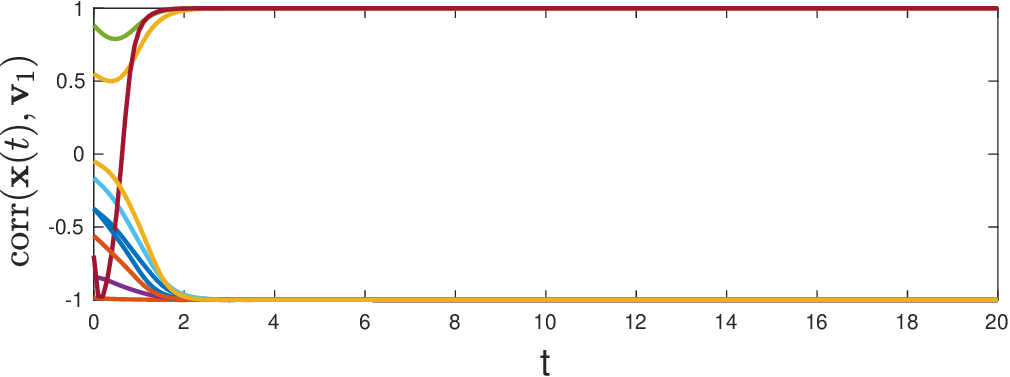}
        \end{minipage}
        }   
        \caption{Single head continuous-time self-attention dynamics \eqref{eq:single-ode}: example of convergence to consensus and bipartite consensus for $ d=3 $ and $ n=10$. In this case, the trajectories $ \bx_i $ of the tokens can be visualized on the unit sphere $ \mathbb{S}^2\subset \mathbb{R}^3 $. (a): all the tokens converge to a consensus equilibrium aligned with the principal eigenvector $ \bv_1 $ of $ F_V$ (dotted red line in the upper panel). In fact the correlation $ {\rm corr}(\bx_i, \bv_1 ) $ converges to 1 (lower panel). (b): bipartite consensus. Some tokens converge to $ \bv_1 $, some other to the antipodal point $ - \bv_1 $, as shown also in the correlation plot (lower panel).}
        \label{fig:3D-example}
\end{figure*}

\paragraph{Small-size example of self-attention dynamics.}
In Fig.~\ref{fig:3D-example} we consider an example of self-attention dynamics with $ d=3 $ and $ n=10 $ tokens. The model considered here is the single head continuous-time system \eqref{eq:single-ode}. In Fig.~\ref{fig:3D-example}(a) convergence is to a consensus point, necessarily aligned to the principal eigenvector $ \bv_1 $ of $F_V$. 
In Fig.~\ref{fig:3D-example}(b), instead, convergence is to a bipartite consensus equilibrium. This equilibrium is also locally asymptotically stable and aligned with $ \bv_1 $.
While computing these equilibria and checking their stability properties can be done analytically (through the explicit calculation of the eigenvalues of the Jacobian linearization at each equilibrium, see \cite{altafini2026multistability}), computing their basin of attraction seems to be analytically impossible.

\paragraph{Self-attention dynamics for a shared-weight transformer.}
Shared-weights, or universal transformers \cite{dehghani2018universal} are a class of transformers in which all weight matrices are identical across all layers. 
In the framework considered in this paper, they give rise to time-invariant dynamical systems.
In particular, the example we consider here, ALBERT (the ``base'' version), is a multihead ($H=12$) shared-weight transformer in which the vector representation of the tokens is in dimension $ d=768$ and the number of layers is $ T =12$. 
We use ALBERT weight matrices in our discrete-time self-attention model \eqref{eq:update-multihead-auton-bis}, meaning that we simplify the $ {\rm LayerNorm}(\cdot) $ into an $L_2 $ norm, and we disregard encoding and final FFN. The attention matrix for ALBERT is full, as in our model. 
For it the principal eigenvalue of the ``layer matrix'' $F$, $ \lambda_1 =3.8624$, is real, positive, simple, and strictly dominant, hence the heuristic extension to non-symmetric weight matrices mentioned in the ``Extensions and Generalizations'' section can be used.

\begin{figure}[!htbp]
 \centering    
   \subfigure[]{
      \begin{minipage}{8cm}
        \includegraphics[trim=0cm 7cm 0cm 0cm, clip=true,width=1\textwidth]{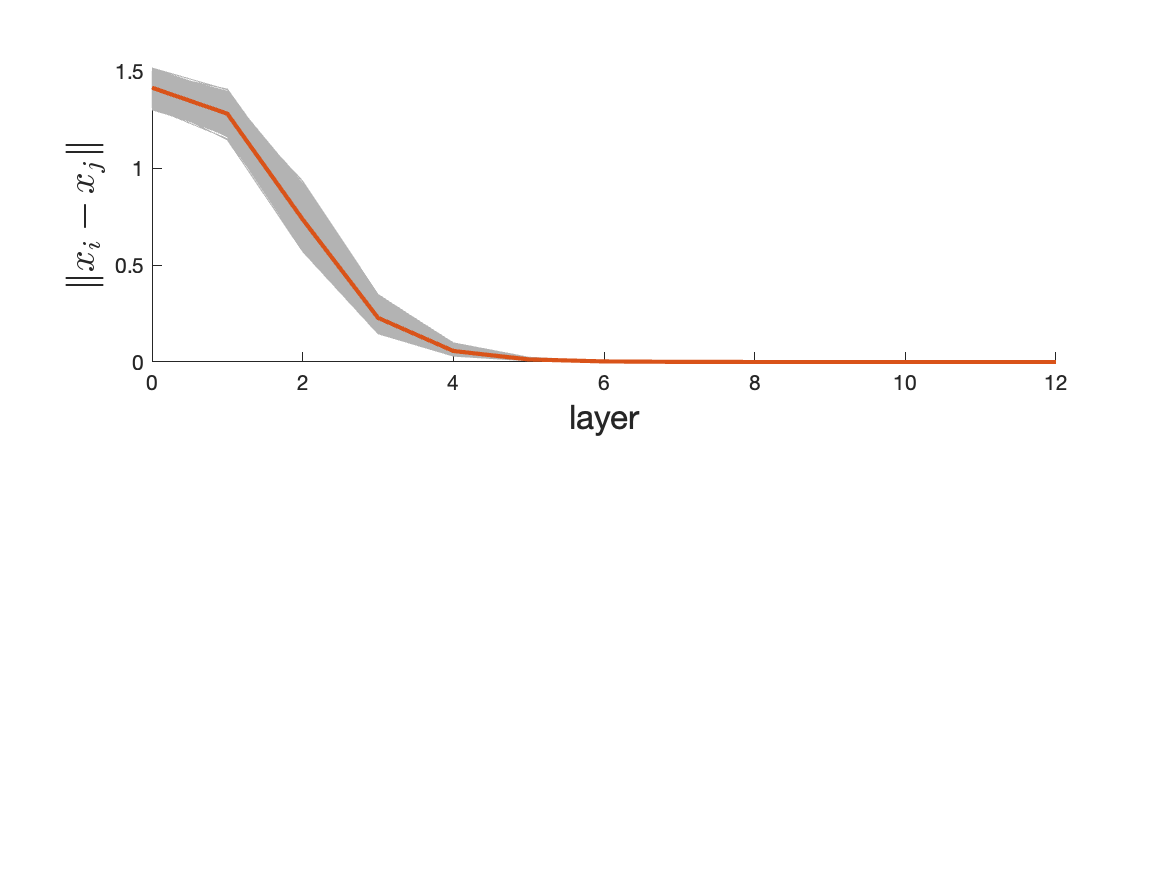}
     \end{minipage}}
   \subfigure[]{
      \begin{minipage}{8cm}
      \includegraphics[trim=0cm 7cm 0cm 0cm, clip=true,width=1\textwidth]{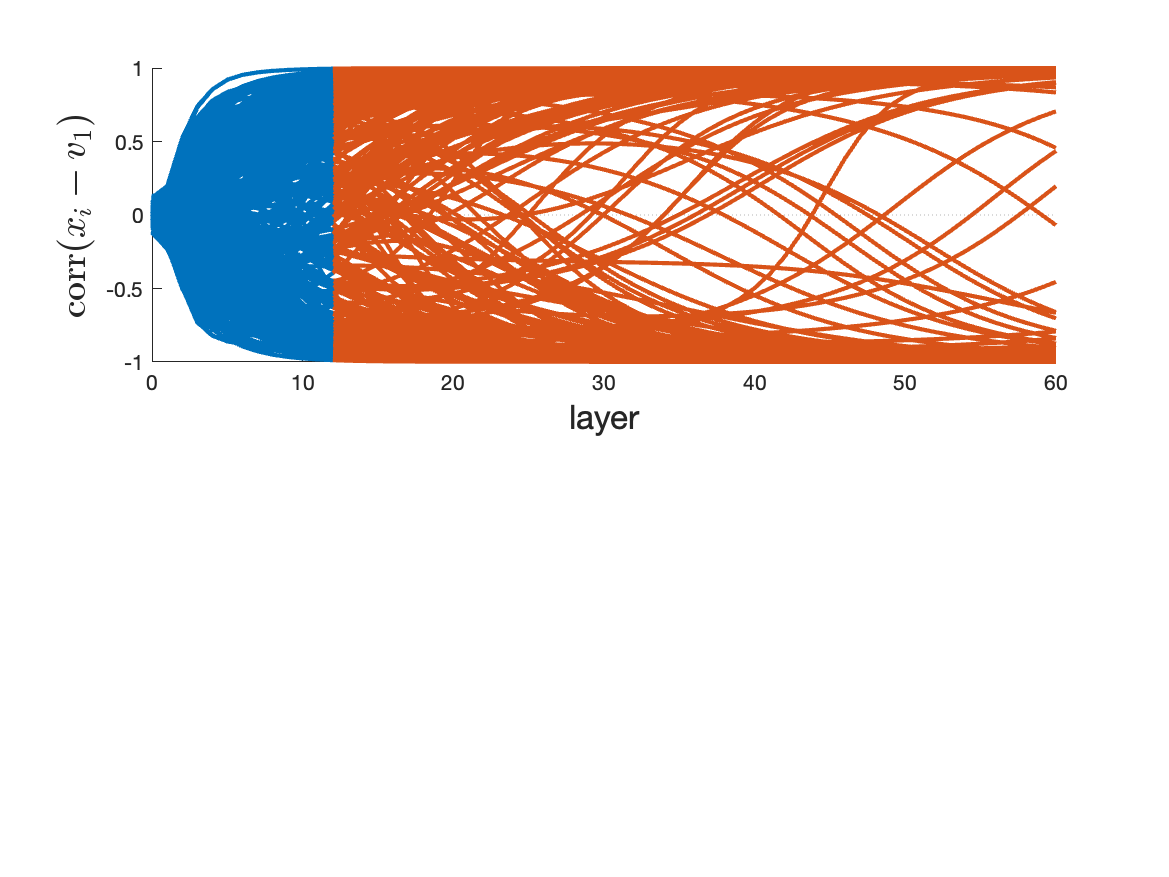}
      \end{minipage}}
   \subfigure[]{
      \begin{minipage}{8cm}
      \includegraphics[trim=0cm 7cm 0cm 0cm, clip=true,width=1\textwidth]{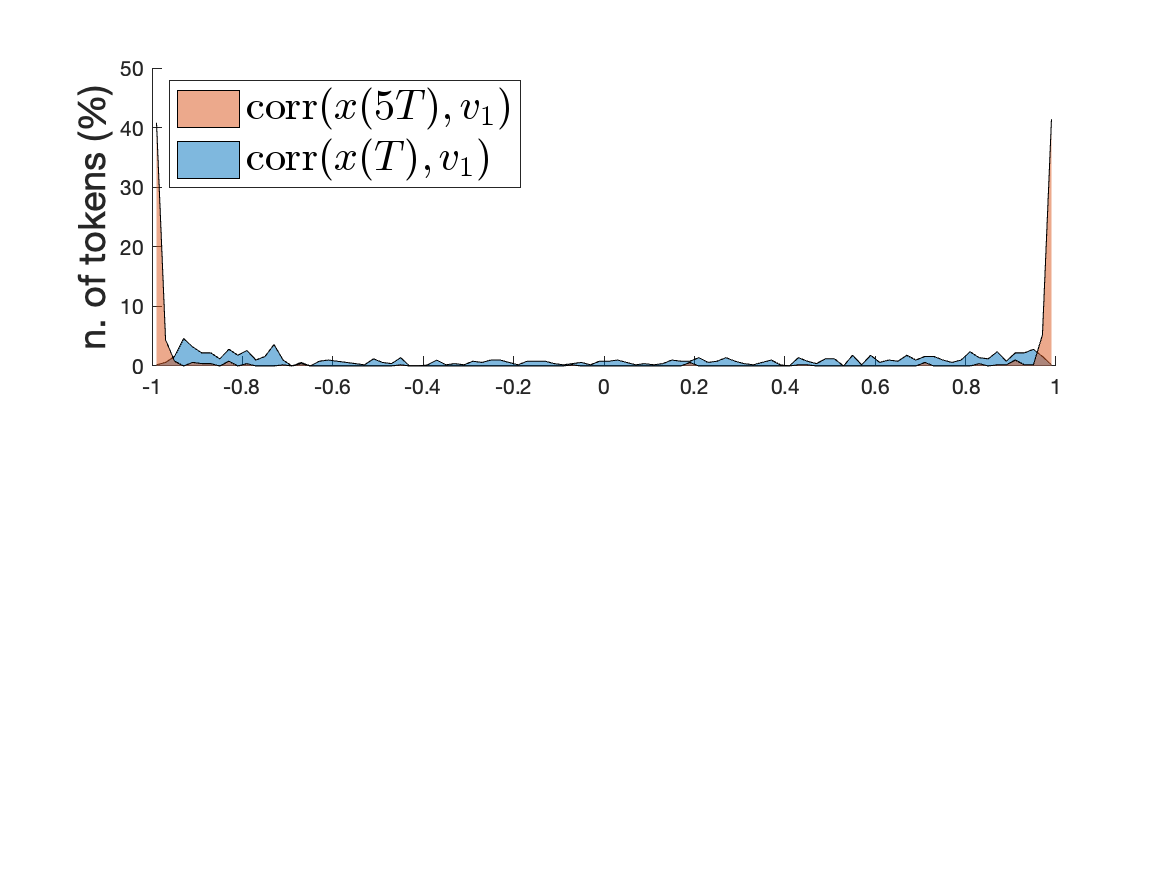}
      \end{minipage}}
        \caption{Example of real shared-weight transformer: ALBERT. (a): Inter-token distance for $ 10^3 $ experiments. As $ \| \bx_i - \bx_j \| \to 0$, the tokens converge to consensus quite quickly (the mean value is shown in red). (b): Correlation between $ \bx_i(t) $ and $ \bv_1 $ for $ t=1, \ldots, T=12$ (in blue) over multiple experiments. If the depth of the transformer is artificially prolonged to $ 5T =60 $ layers, then the correlation with $ \pm \bv_1 $ increases significantly (red part of the plot). 
        (c): Histogram of the correlation between $ \bx_i(T) $ and $ \bv_1 $ at $T=12$ layers (blue) and at $ 5 T =60 $ layers (red) over $ 10^3 $ experiments. On the longer time horizon (red histogram) convergence to $ \pm \bv_1 $ is clearly visible.
        }
        \label{fig:ALBERT}
\end{figure}

In Fig.~\ref{fig:ALBERT} we consider $ 10^3 $ experiments with $ n=20 $ tokens, using the true time-horizon of $ T=12 $ time steps given by the depth of the transformer.
Fig.~\ref{fig:ALBERT}(a) shows that the intertoken distance $ \| \bx_i - \bx_j \| $ tends to vanish rather quickly, meaning the tokens quickly align with each other. 
In the short time horizon given by $ T=12$, it is difficult to see if this alignment coincides also with the direction the principal eigenvector $ \bv_1 $ of $F$, see Fig.~\ref{fig:ALBERT}(b) and~(c).
It is worth mentioning that in this transformer the spectral gap $ \lambda_1 - \lambda_2 = 0.089 $ is very small and the two associated eigenvectors are essentially collinear ($ {\rm corr}(\bv_1, \bv_2 ) =0.98 $), which also contributes to slow down convergence.

However, if following \cite{abella2024asymptotic} we artificially prolong the depth of the transformer by adding more identical layers, then we see that alignment with $ \bv_1 $ indeed occurs, see red trajectories and histogram in Fig.~\ref{fig:ALBERT}(b) and~(c).
As can be deduced by these figures, both $\bv_1 $ and $ - \bv_1 $ consensus equilibria are attractors for the dynamics.

\begin{figure}[!htbp]
 \centering    
   \subfigure[]{
      \begin{minipage}{8cm}
        \includegraphics[trim=0cm 7cm 0cm 0cm, clip=true,width=1\textwidth]{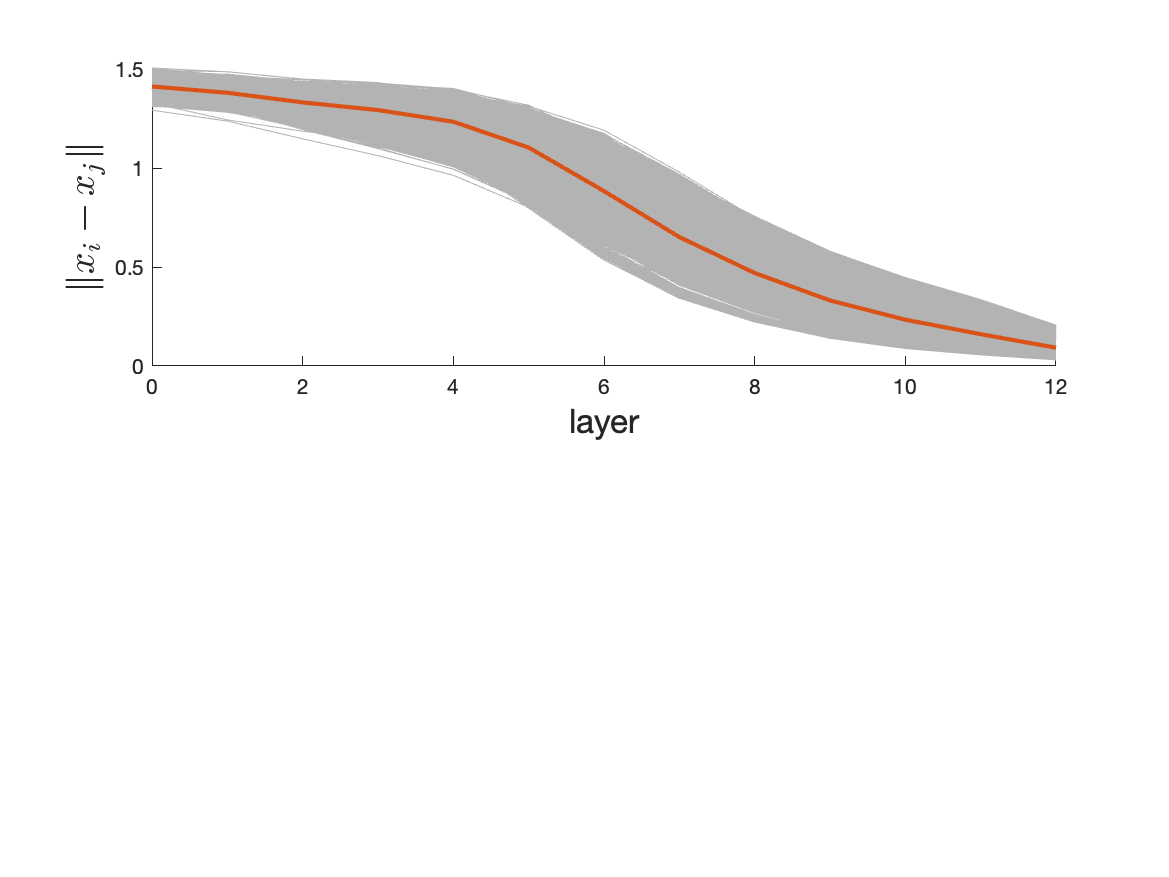}
     \end{minipage}}
   \subfigure[]{
      \begin{minipage}{8cm}
      \includegraphics[trim=0cm 7cm 0cm 0cm, clip=true,width=1\textwidth]{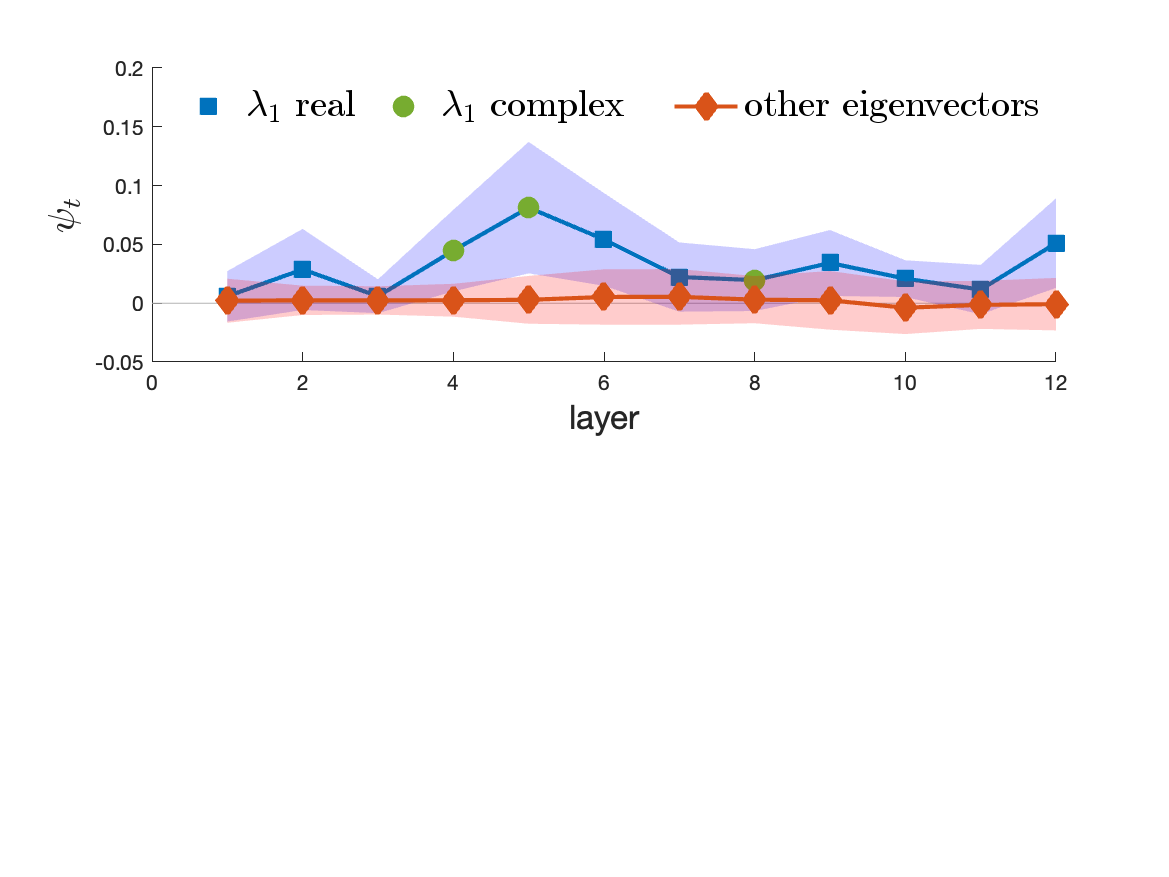}
      \end{minipage}}
   \subfigure[]{
      \begin{minipage}{8cm}
      \includegraphics[trim=0cm 0cm 0cm 0cm, clip=true,width=1\textwidth]{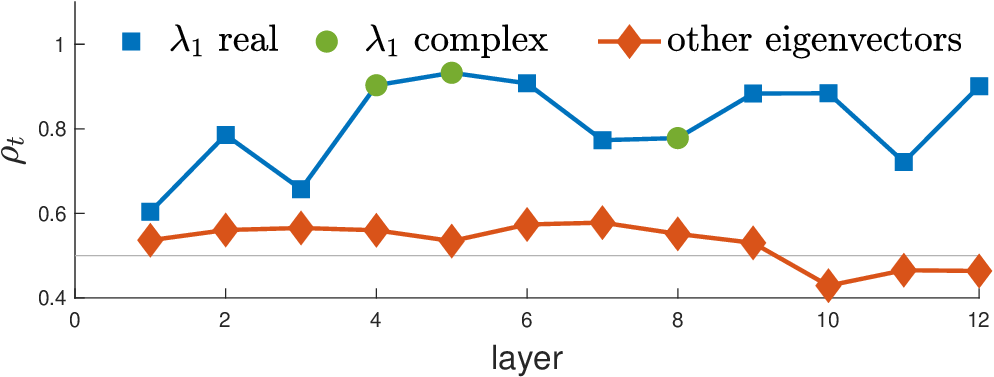}
      \end{minipage}}
  \caption{Example of a transformer with layer-varying weights: BERT. (a): Inter-token distance across layers for $ 10^3 $ experiments. Even with the small number of layers $ (T=12$), $ \| \bx_i - \bx_j \| $ decreases rapidly towards 0, meaning that the tokens approach consensus (the mean value is shown in red).
(b): Values of correlation increment $\psi_t$  (blue mean and standard deviation) across layers for $ 10^4 $ tokens. At each layer, the real (blue square) or complex (green disk) character of $ \lambda_{1,t}$ is shown. The red mean and standard deviation represent the same correlation increment quantity computed for the remaining (non-principal) eigenvectors of layer matrix $ F_t $. 
The blue curve for $ \psi_t $ is always above 0 and above the red curve.
 (c): Values of the probability of increment $\rho_t$ (blue mean and standard deviation) across layers. Blue squares correspond to real $ \lambda_{1,t}$ and green disks to complex $ \lambda_{1,t}$. 
 In red, the mean and standard deviation of the probability of alignment increment w.r.t. the other (non-principal) eigenvectors of $ F_t $. 
 Also here the blue curve is always above $ 0.5 $ and above the red curve.}
  \label{fig:psi_rho_selected}
  \end{figure}

\paragraph{Self-attention dynamics on a transformer with layer-varying weights.}
Most real transformers are not shared-weight, see Table~\ref{tab:transformers}, meaning that the dynamical systems we can associate to them must be time-varying. 
Time-variability normally does not hamper consensus in a self-attention dynamics model such as \eqref{eq:self-att-simple3} (or its corresponding multihead equivalent). 
In Fig.~\ref{fig:psi_rho_selected}(a) we show the intertoken distance $ \| \bx_i - \bx_j \| $ for a BERT transformer (in the ``base'' version, characterized by $ d=768$, $ H=12$ and $ T=12$).
The setting considered in Fig.~\ref{fig:psi_rho_selected} is $ L_2 $ norm, no embedding, no FFN and $ n=10 $ tokens. 
Intertoken consensus is essentially achieved already after $ T=12$ time steps / layers.
However, as mentioned in the ``Extensions and Generalizations'' section, the time-varying setting implies that the layer matrix $F_t $ has principal eigenvector $ \bv_{1,t}$ that changes with the layer index $ t$. 
Consequently, we cannot expect an incrementally growing alignment of the tokens with $ \bv_{1,t}$ as $ t$ grows. 
Nevertheless, we can check if at a step $ t$ the tokens still tend to align themselves with the direction of $ \bv_{1,t}$ when they pass through the $t$-th layer of the transformer. 
The quantity that we need to monitor is then the increment in correlation between $ \bx_i $ and $ \bv_{1,t}$ passing from $ \bx_i(t) $ to $ \bx_i(t+1)$.

A complication is that, since real $ F_t $ are not symmetric, there is no guarantee that $ \lambda_{1,t}$ is real. 
If at a layer the principal eigenvalue is complex, $ \lambda_{1:2,t} = \alpha \pm i \beta $ (and $ {\rm Re}(\lambda_{1:2,t}) >  {\rm Re}(\lambda_{k,t})  $, $ k=3, \ldots, d$), then rather than a ``tilting'' towards an eigendirection, the vector $ \bx_i $ rotates in the 2-dimensional subspace generated by the real and imaginary part of $ \bv_{1,t}$. 
In this case, denoting $ P = [{\rm Re} (\bv_{1,t} ) \; {\rm Im}(\bv_{1,t}) ]$, we expect that  the projection onto $ {\rm span}(P) $,  $ \bx_i^{\rm pr} = P P^\dagger \bx_i $, increases as the tokens pass through the $t$-th layer. 
Because of the attention coefficients, we cannot expect this to happen to all tokens at all layers, but for each layer $t$ we can compute the average correlation increment 
\beq
\psi_t = \begin{cases} 
\psi(\bv_{1,t}) & \text{if $ \bv_{1,t} $ real} \\
\psi(\bx_i^{\rm pr}) & \text{if $ \bv_{1,t} $ complex} 
\end{cases}
\label{eq:psi_t}
\eeq
where
\begin{align*}
& \psi(\bv_{1,t})  = \mathbb{E}\left[ \left|\mathrm{corr} (\bx_i{(t+1)},\bv_{1,t})\right|-\left|\mathrm{corr}(\bx_i{(t)},\bv_{1,t})\right| \right] \\
& \psi(\bx_i^{\rm pr})  =\\
& \quad  =  \mathbb{E}\! \left[ \left| \mathrm{corr}(\bx_i{(t+1)},\bx_i^{\rm pr}(t+1))\right|-\left|\mathrm{corr}(\bx_i{(t)},\bx_i^{\rm pr} (t))\right| \right] 
\end{align*}
are computed over a sufficiently large number of token vectors, and the probability of increment 
\beq
\rho_t = \begin{cases} 
\rho(\bv_{1,t}) & \text{if $ \bv_{1,t} $ real} \\
\rho(\bx_i^{\rm pr}) & \text{if $ \bv_{1,t} $ complex} 
\end{cases}
\label{eq:rho_t}
\eeq
where, analogously,
\begin{align*}
& \rho(\bv_{1,t}) = \mathbb{P}\!\left[\left|\mathrm{corr}(\bx_i{(t+1)},\bv_{1,t})\right|>\left|\mathrm{corr}(\bx_i{(t)},\bv_{1,t})\right|\right] \\
& \rho(\bx_i^{\rm pr})  =\\
& \quad =  \mathbb{P}\!\left[\left|\mathrm{corr}(\bx_i{(t+1)},\bx_i^{\rm pr}(t+1))\right|>\left|\mathrm{corr}(\bx_i{(t)},\bx_i^{\rm pr}(t))\right|\right] .
\end{align*}

In Fig.~\ref{fig:psi_rho_selected}(b) and (c) we show the values of $\psi_t$  and $\rho_t$ for the BERT transformer. At each layer $t$ we compute the principal eigenvalue $ \lambda_{1,t}$ of $F_t $. Real $ \lambda_{1,t}$ are shown with a red square, and complex $ \lambda_{1,t}$ with a green circle. $10^3 $ experiments with $ n=10$ tokens are considered. 
Values $\psi_t>0$  and $\rho_t > 0.5$ imply that the tokens tend to become more aligned with $\bv_{1,t} $ (or with the corresponding 2-dimensional subspace for complex principal eigenvalues) when passing through layer $t$, indicating that the layer behaves analogously to a single step of the power method applied to $F_t$.
For each layer, the mean of $\psi_t $ over the $ 10^3 $ trajectories (blue curve in  Fig.~\ref{fig:psi_rho_selected}(b)) is compared with the mean increment over all remaining eigenvectors $ \bv_{k,t}$ of $F_t$ (denoted ``other eigenvectors'' and shown in red in Fig.~\ref{fig:psi_rho_selected}(b)). Indeed in Fig.~\ref{fig:psi_rho_selected}(b) it is always $ \psi_t >0 $, and the blue curve is always above the red curve.
Similar considerations holds for $ \rho_t$:  in Fig.~\ref{fig:psi_rho_selected}(c) $ \rho_t > 0.5$ for all $t$, and the blue curve for $ \rho_t $ is always above the red curve for the same probability of increment along the remaining eigenvectors.

\section{Some open problems}

\paragraph{How to avoid consensus?}
Quoting the title of \cite{abellaconsensus} it seems that for the self-attention dynamics \eqref{eq:self-att-simple1} (or \eqref{eq:single-ode}) ''consensus is all you get''.
Recall that consensus in concrete terms corresponds to oversmoothing, and is an undesired behavior in a transformer because all tokens become equal, a meaningless outcome in a context like next token prediction. 
So how is a real transformer avoiding consensus? 

The literature on the topic is vast and somewhat contradictory, due to the analysis (and experiments) carried out under different settings \cite{dong2021attention,dovonon2024setting,giorlandino2025two,noci2022signal,nguyen2023mitigating,scholkemper2024residual,shi2022revisiting,wu2024role,zhai2023stabilizing}.
The ingredients that are recurrently mentioned as helping to prevent oversmoothing are the following: 
\bite
\item Residual connections and scaling of the residual branch: Adding the input of an attention block to its output $\bo_i(t)$ as in \eqref{eq:LN-resid} ensures that the original token features bypass the averaging (that is, smoothing) effect of self-attention, retaining richer information in the token vector. The parameter $ \eta $ in \eqref{eq:LN-resid} can be used to decide the importance of the residual branch $ \bo_i(t) $ and hence the speed of convergence to consensus \cite{dong2021attention,noci2022signal}. This particularly relevant when the number of layers $T$ is finite, as in a real transformer. In fact, a rule to avoid oversmoothing proposed in \cite{noci2022signal} is to choose the depth-dependent scaling $\eta \approx \frac{1}{\sqrt{T}}$ when also the FFN part is considered. 

\item Controlling the spectrum of $F$. It is mentioned in \cite{dovonon2024setting} that, in the single head and time-invariant case, when the spectral gap $ \lambda_1 - \lambda_2 $ of $ F_V$ is small then oversmoothing (that is consensus) is more easily avoided.
However our example of Fig.~\ref{fig:ALBERT} seems to indicate that rather than hampering consensus, the small spectral gap slows down convergence to $ \bv_1 $, that is, it impacts the alignment speed with the principal eigenvector of $ F_V$. 
In the asymptotic analysis ($ T \to \infty $) the spectral gap is irrelevant.

\item Controlling the spectrum of $A(\bx)$. 
Ref. \cite{dovonon2024setting} (and also \cite{saada2024mind}) mention the spectrum (and spectral gap) in the attention matrix $A(\bx)$ as another parameter to control to avoid consensus. Obviously, apart from the eigenvalue $1$  associated to the row stochasticity property, the spectrum of $A(\bx) $ depends on the token $\bx_i$, and varies with them. A silent assumption in the reasoning of \cite{dovonon2024setting} (and \cite{saada2024mind}) seems to be that $A(\bx) $ can be approximated by a constant matrix. The argument appears to us a bit controversial (and circular), because $A(\bx )$ that stays constant in the inference dynamics \eqref{eq:self-att-simple1} normally corresponds to the tokens having reached an equilibrium point. For instance, the uniform matrix $ A(\bx) = \frac{1}{n} \mathds{1} \mathds{1}^T $ we use in the multiagent Oja flow  (and \cite{noci2022signal} used before us) corresponds to an equilibrium point which is a consensus, which is exactly the state that one aims to avoid. 
The only other explicit cases we know in which the attention matrix is constant  correspond to trivial choices of query and key matrices (for instance $ F_Q^T F_K = 0 $, which also results in a uniform attention), not representative of real learned weight matrices\footnote{During training, especially in the early phase, the attention matrix may be approximately uniform if the initial choices of the weight matrices is very small (near the origin), as is normally done in the so-called rich feature learning training regime \cite{woodworth2020kernel}. Here we are however dealing only with the inference phase, in correspondence of which the fully trained weight matrices are normally not small, and do not posses any particular symmetry, hence should not be leading to a uniform $A(\bx)$.}.

\item Masked attention and layer normalization: it is shown in \cite{wu2024role} that oversmoothing can be avoided by a combination of masked attention and layer normalization (an $ L_2 $ norm in \cite{wu2024role}). For causal attention, in particular,  equilibria (which numerically appear to be attractors) other than consensus-like can be created by proper choices of the weight matrices $ F_{Q,t}$, $ F_{K,t}$, and $ F_{V,t}$.
It is however not clear how generic these matrices can be\footnote{In the proof of their main result, Theorem~3, the authors of \cite{wu2024role} use $ F_{Q,t}= F_{K,t} =0$ $ \forall \, t$, which renders $A_t $ constant and with uniform rows in the lower triangular block, and is not a generic choice, see comments above on controlling the spectrum of $A(\bx)$.}.

\eite


\paragraph{Multistability: only for toy models?}
While examples of multistable self-attention systems abound in single-head continuous-time models like \eqref{eq:single-ode}, they seem to be much rarer in discrete-time, and to have minuscule domains of attractions, except of course for the consensus point aligned with the principal eigenvector $ \bv_1 $ (or with $ - \bv_1 $). 
An even stronger empirical observation holds when passing from single head to multihead: multistability never shows in simulation, but ruling it out analytically is out of reach for now. 

\paragraph{How to compute equilibria for masked attention?}
For full attention matrices, the locus of all possible classes of equilibria of the self-attention dynamics \eqref{eq:self-att-simple1} and \eqref{eq:single-ode} was computed in \cite{altafini2026multistability,altafini2027asymptotic}. This calculation relies heavily on the intuition we get from the simpler multiagent Oja flow system (which hinges on the uniform attention case). Other types of masked attention have not been investigated in such detail.  In the  case of causal attention, in particular, some special cases are investigated in \cite{abella2024asymptotic,wu2024role}, but no systematic analysis is available yet. 
Intuitively, the first token attends only to itself, hence it is a fixed point of the dynamics.  All other tokens should converge to it asymptotically, hence generically consensus should be achieved \cite{abella2024asymptotic}, at least in the shared parameter case.

\paragraph{Dealing with the $\beta >1 $ case}
The presence of an inverse temperature parameter $ \beta $ in \eqref{eq:att-beta} alters the dynamics of self-attention. 
It simplifies the model for $ \beta<1 $, as the dynamics get closer to the uniform regime, of which the multiagent Oja flow is the extreme case: $ \beta=0$. 
It however complicates the system when $ \beta >1 $. 
It is claimed in \cite{geshkovski2024dynamic,geshkovski2025mathematical} that this leads to long-time metastable states, with the system rapidly forming clusters, which merge into a consensus equilibrium only on a much longer time scale. 
The language normally used to describe this regime is the mean-field language \cite{geshkovski2024dynamic,geshkovski2025mathematical}, in which each token depends on an empirical measure of all other tokens (called ``particles'' in this literature). It is not clear how to bypass this formalism and deal with this case in a more canonical dynamical system approach. 
It might require to apply singular perturbation theory to multiagent dynamics on spheres. 

\section{Conclusion}
It is a rather interesting fact that the core mechanism of a transformer architecture is (or can be interpreted as) a dynamical system, and that dynamical system tools can help us understand how these algorithms work. The first consideration that this observation raises is that models and model-based principles remain indispensable in the era of black-box learning, even (paradoxically) for explaining those very same algorithms that are not derived from physical principles. The second is that some of the most useful tools are the very ones that the field of control systems has been using since decades: self-attention is in essence a multiagent system, and notions such as stability, consensus, and convergence are part of the language needed to characterize the behavior of transformer algorithms. The third is that transformers are just one of several settings in which we believe (quoting \cite{abella2026deep}) that a ``control vantage point'' can have an impact; several other, equally interesting, examples are mentioned in the other papers of this special issue.

\section{ACKNOWLEDGMENTS}
Work supported in part by the Swedish Research Council (grant n. 2024-04772) and by the Wallenberg AI, Autonomous Systems and Software Program (WASP) funded by the Knut and Alice Wallenberg Foundation. Computational resources were provided by the National Academic Infrastructure for Supercomputing in Sweden (NAISS), funded by the Swedish Research Council.

\bibliographystyle{abbrv}
 \bibliography{References}
\end{document}